\documentclass{article}

\usepackage{microtype}
\usepackage{graphicx}
\usepackage{subcaption}
\usepackage{booktabs} 
\usepackage{xcolor}
\usepackage{colortbl}

\usepackage{hyperref}
\usepackage{multirow}

\usepackage[preprint]{icml2027}
\renewcommand{\algorithmicrequire}{\textbf{Input:}}
\renewcommand{\algorithmicensure}{\textbf{Output:}}

\hypersetup{
  pdfauthor={Zeyang Zhang, Tieliang Gong, Junyan Lu, Jialun Wu, Hong Chen},
  pdfsubject={Preprint}
}

\usepackage{amsmath}
\usepackage{amssymb}
\usepackage{mathtools}
\usepackage{amsthm}

\theoremstyle{plain}
\newtheorem{theorem}{Theorem}[section]
\newtheorem{proposition}[theorem]{Proposition}

\newtheorem{corollary}[theorem]{Corollary}
\theoremstyle{definition}

\theoremstyle{remark}

\icmltitlerunning{Risk-Regularized Spectral Recycling for Continual Low-Rank Adaptation}

\begin{document}

\twocolumn[
  \icmltitle{Risk-Regularized Spectral Recycling for Continual Low-Rank Adaptation}

  \begin{center}
    \textbf{Zeyang Zhang}$^{1}$ \qquad
    \textbf{Tieliang Gong}$^{1,\dagger}$ \qquad
    \textbf{Junyan Lu}$^{1}$ \qquad
    \textbf{Jialun Wu}$^{2}$ \qquad
    \textbf{Hong Chen}$^{3}$

    \vspace{0.12in}

    {\small
    $^{1}$School of Computer Science and Technology, Xi’an Jiaotong University, China\\
    $^{2}$School of Computer Science, Northwestern Polytechnical University\\
    $^{3}$College of Informatics, Huazhong Agricultural University\\
    $^{\dagger}$Corresponding author
    }
  \end{center}

  \icmlkeywords{Continual Learning, Low-Rank Adaptation, Spectral Optimization, Functional Drift}

  \vskip 0.2in
]

\makeatletter
\icml@noticeprintedtrue
\makeatother

\begin{abstract}
Although low-rank adaptation (LoRA) is effective for continual learning, prevailing methods freeze retained output subspaces and decouple compression from adaptation, preventing safe direction reuse across disjoint input supports while permitting historical drift. To resolve this issue, we propose \textbf{R}isk-Regularized \textbf{S}pectral \textbf{R}ecycling (RSR-LoRA), which penalizes input-conditioned functional drift to jointly replace the rank-$R$ adapter via a covariance-weighted quadratic surrogate. Its closed-form global minimizer strictly outperforms output-frozen updates under shared outputs, while a Recursive Covariance Spectral Majorant (RCSM) certifies empirical drift bounds without storing past features. We further derive an exact structured solver with transactional backtracking to maintain a single mergeable adapter efficiently. Extensive experiments across continual learning benchmarks demonstrate that RSR-LoRA achieves superior performance under a fixed adapter capacity.
\end{abstract}

\section{Introduction}
\label{sec:intro}

\begin{figure}[t]
  \centering
    \begin{subfigure}[b]{0.495\columnwidth}
        \centering
        \includegraphics[width=\linewidth]{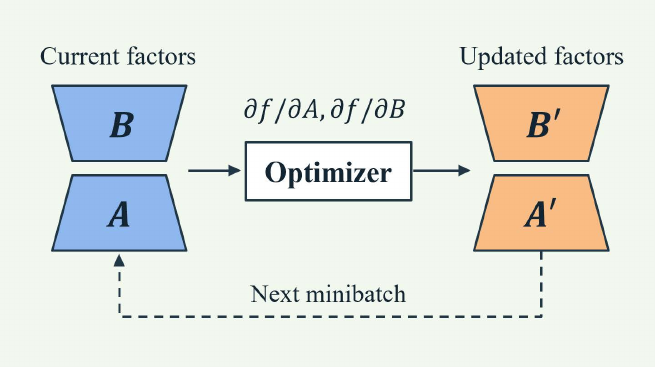}
        \caption{Standard update}
        \label{fig:1a}
    \end{subfigure}
    \hfill
    \begin{subfigure}[b]{0.481\columnwidth}
        \centering
        \includegraphics[width=\linewidth]{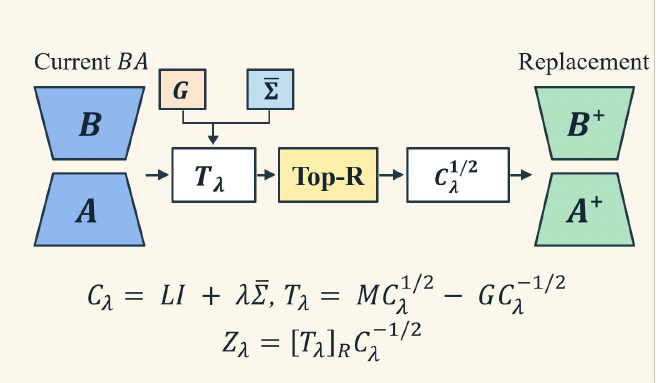}
        \caption{Subspace replacement}
        \label{fig:1b}
    \end{subfigure}

    \begin{subfigure}[b]{0.488\columnwidth}
        \centering
        \includegraphics[width=\linewidth]{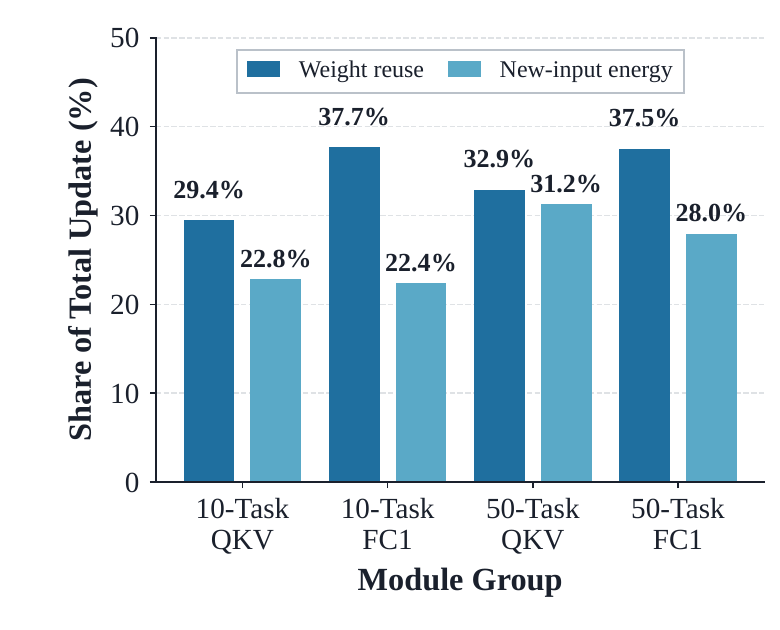}
        \caption{Update share}
        \label{fig:1c}
    \end{subfigure}
    \hfill
    \begin{subfigure}[b]{0.488\columnwidth}
        \centering
        \includegraphics[width=\linewidth]{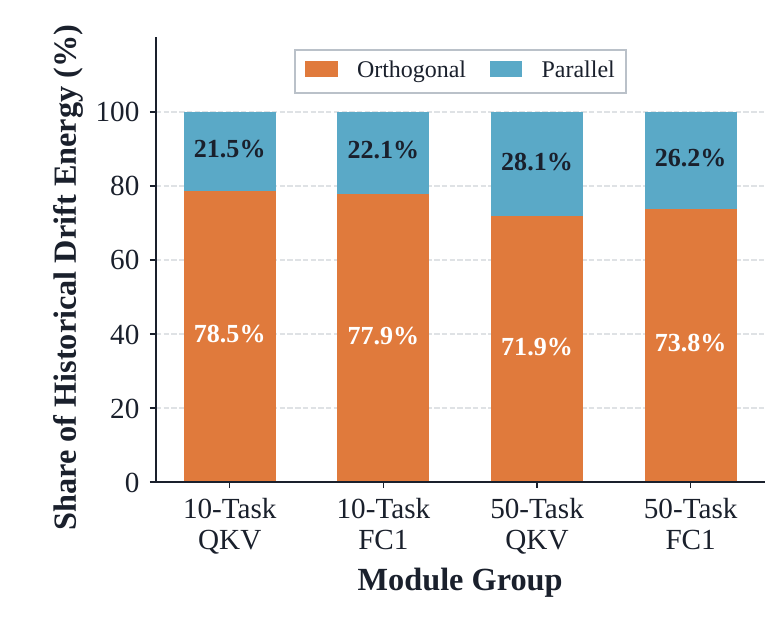}
        \caption{Drift energy}
        \label{fig:1e}
    \end{subfigure}

    \begin{subfigure}[b]{0.9\columnwidth}
        \centering
        \includegraphics[width=\linewidth]{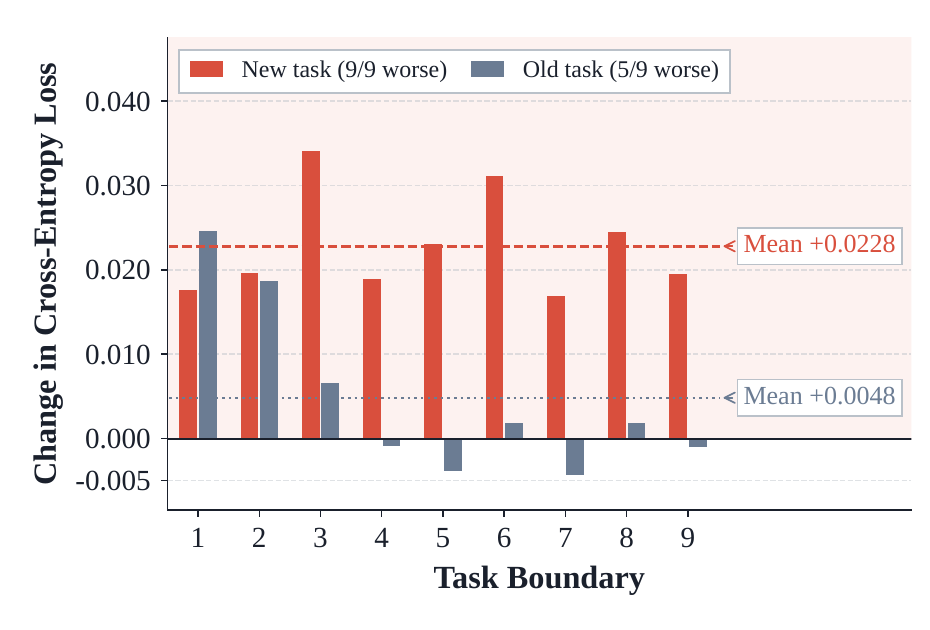}
        \caption{Change in cross-entropy loss}
        \label{fig:1d}
    \end{subfigure}
  \caption{Motivation and empirical diagnostics of output-subspace freezing. (a)~Conventional optimizer-based factor updates. (b)~Joint spectral replacement in RSR-LoRA. (c)~Historical output-direction reuse in parameter updates and new-input responses. (d)~Decomposition of historical functional drift energy. (e)~Higher loss when output reuse is blocked.}
  \label{fig:motivation}
\end{figure}

Continual learning (CL) aims to enable models to sequentially acquire knowledge from non-stationary task streams without forgetting previously learned knowledge \cite{rebuffi2017icarl,zhou2023pycil}. Owing to the strong generalization capability of pretrained models, the focus of continual learning has increasingly shifted toward continual adaptation built upon pretrained backbones \cite{zhou2025revisiting}. Nevertheless, even pretrained models remain highly susceptible to catastrophic forgetting during sequential updates, as adapting to new tasks can overwrite representations critical to earlier tasks \cite{kirkpatrick2017overcoming}.

Parameter-efficient fine-tuning (PEFT) methods mitigate this issue by freezing pretrained model weights and learning lightweight adapters \citep{hu2021lora}. Existing continual LoRA approaches primarily preserve past knowledge by isolating task updates in parameter or output subspaces, or by compressing and freezing retained directions \citep{liang2024inflora,li2026energy}. However, output-subspace freezing can impose unnecessary restrictions on adaptation while providing limited control over historical functional drift. Figure~\ref{fig:motivation} illustrates these two
potential limitations through empirical diagnostics. First, continual updates exhibit substantial reuse of historical output directions on new inputs (Figure~\ref{fig:motivation}c). Removing the corresponding parallel components from learned updates increases new-task cross-entropy at all nine examined task boundaries (Figure~\ref{fig:motivation}e), suggesting that these directions contribute to new-task adaptation. Second, the output-orthogonal component accounts for over 71\% of the measured historical drift energy (Figure~\ref{fig:motivation}d), indicating that output orthogonality alone does not eliminate functional changes on historical inputs.

To resolve both limitations, we introduce \textbf{Risk-Regularized Spectral Recycling (RSR-LoRA)} in Figure~\ref{fig:motivation}b, which shifts the unit of continual protection from output-subspace freezing to \emph{input-conditioned functional drift}. Instead of decoupling historical compression from a frozen orthogonal complement, RSR-LoRA updates a single rank-$R$ adapter in place by minimizing a covariance-penalized quadratic surrogate. Because the penalty depends directly on how parameter changes act on historical inputs, RSR-LoRA freely recycles existing output directions across disjoint input supports without expanding rank, while explicitly suppressing updates that perturb historical predictions.

Concretely, RSR-LoRA formulates each adaptation step as a rank-constrained surrogate problem regularized by a compact positive semidefinite covariance majorant. We show that this problem admits a closed-form whitened Eckart--Young global minimizer that dominates same-rank local updates and achieves a strict loss advantage over output-frozen complements when tasks share output directions on disjoint inputs. To maintain historical input statistics across tasks without storing raw features, we design the \textbf{Recursive Covariance Spectral Majorant (RCSM)}, which recursively upper-bounds the empirical second moment in constant per-layer storage and yields certified drift and historical-risk guarantees. To execute this update efficiently in practice, we derive an algebraically exact structured solver that avoids dense covariance inversion and full SVDs, paired with fixed-$\lambda$ transactional curvature backtracking to preserve a single mergeable adapter across arbitrarily many tasks.

Our main contributions are summarized as follows:
\begin{itemize}
  \item  \textbf{A response-centric view of protection.} We propose
RSR-LoRA, which penalizes changes in historical responses instead of
freezing output directions, and re-optimizes the whole rank-$R$ adapter
at each step. We prove that it can reuse historical output directions
with zero drift across orthogonal inputs, where output-frozen updates
incur an irreducible loss. 
  \item  \textbf{An exact and compact algorithm.} Each surrogate step
admits a closed-form global minimizer, computed on a small core without
dense inversion or full SVD. A recursive covariance majorant (RCSM)
summarizes past inputs in fixed per-layer memory and certifies
per-update historical risk without storing features.
  \item \textbf{Empirical validations.} Extensive experiments demonstrate that RSR-
LoRA achieves superior performance across
class-incremental benchmarks and competitive
domain-incremental performance with fixed adapter
capacity. Controlled studies further characterize
the effects of direction reuse and functional-drift
regularization. 
\end{itemize}

\section{Related Work and Contribution Boundary}
\label{sec:related}

\textbf{Continual Learning.} Continual learning trains a model sequentially on non-stationary tasks without revisiting prior data, facing catastrophic forgetting as new updates overwrite earlier knowledge. Traditional approaches fall into four categories. \emph{Replay-based methods} rehearse past distributions using stored exemplars or synthetic samples \citep{rebuffi2017icarl,lopez2017gradient,buzzega2020dark}. \emph{Regularization-based methods} penalize updates to parameters deemed important for prior tasks \citep{kirkpatrick2017overcoming,zenke2017continual,aljundi2018memory}. \emph{Distillation-based methods} preserve historical representations by aligning current logits or features with a frozen previous snapshot \citep{li2017learning,hou2019learning,douillard2020podnet}. \emph{Architecture-based methods} isolate task knowledge by dynamically expanding modules or allocating task-specific parameters \citep{rusu2016progressive,yan2021dynamically,zhou2022model}.

\textbf{Continual Learning with Pretrained Models.} Pretrained backbones have spurred parameter-efficient continual learning. Prompt-based methods such as L2P \citep{wang2022learning}, DualPrompt \citep{wang2022dualprompt} and CODA-Prompt \citep{smith2023coda} encode knowledge via learnable prompts but risk interference and retrieval errors. Adapter-based methods insert lightweight modules into frozen backbones. EASE \citep{zhou2024expandable} expands task-specific subspaces, SSIAT \citep{tan2024semantically} compensates semantic shift without exemplars and TUNA \citep{wang2025integrating} combines task-specific and universal adapters for shared and distinctive features.

More recently, continual LoRA methods have advanced parameter-efficient adaptation through structured low-rank updates. InfLoRA \citep{liang2024inflora} constrains new updates to subspaces orthogonal to historical gradients to suppress interference. $\text{E}^2$-LoRA \citep{li2026energy} compresses past updates along principal output-energy directions, freezes the retained output basis and adapts subsequent tasks within the orthogonal output complement. EWC-LoRA \citep{zheng2026revisiting} and PaLoRA \citep{li2026palora} regularize a shared adapter via weight-space importance or effective-rank pacing. Nevertheless, input-orthogonal methods typically decouple historical basis construction from rank-constrained replacement or accumulate task-specific modules, whereas output-subspace freezing overprotects reusable output directions while leaving historical input drift underprotected. By coupling compression and adaptation into a single joint optimization problem, RSR-LoRA enables safe output-direction reuse with certified empirical drift control.

\section{Theoretical Analysis}
\label{sec:theory}

\subsection{Preliminary and Motivation}
\label{sec:setup}

\textbf{Continual Low-Rank Adaptation.} Let $W_0 \in \mathbb{R}^{d_o \times d_i}$ denote a frozen pre-trained weight matrix of a linear layer. In continual learning, tasks arrive sequentially. Before learning task $t$, the adapted model weight is $W_{t-1} = W_0 + M$, where $M$ accumulates past adaptations. Standard continual LoRA methods learn an incremental low-rank update $\Delta W_t = B_t A_t$ with rank $r \ll \min(d_o, d_i)$ so that $W_t = W_{t-1} + \Delta W_t$. The central challenge is to mitigate cross-task interference without exhausting the finite capacity needed for future tasks.

\textbf{Motivation.} Prior subspace-isolation methods typically decouple historical basis compression from new-task adaptation. While input- or gradient-orthogonal projections \cite{saha2021gradient,liang2024inflora} can preserve historical predictions on disjoint inputs, they do not jointly recycle a single fixed-rank adapter. conversely, output-subspace freezing \cite{li2026energy} directly prohibits zero-drift reuse of shared output directions across disjoint input supports while providing limited control over historical input drift (Figure~\ref{fig:motivation}c--e).

Accordingly, we shift the unit of protection to the \emph{functional drift} induced by a parameter change $D$ on historical inputs $x \in \mathbb{R}^{d_i}$ with uncentered second moment $\Sigma = \mathbb{E}[xx^\top]$:
\begin{equation}
  v_\Sigma(D) = \mathbb{E}\|Dx\|_2^2 = \operatorname{tr}(D \Sigma D^\top).
  \label{eq:functional_drift}
\end{equation}
Rather than freezing a truncated basis and appending an orthogonal increment, we maintain a single shared adapter $M = BA$ ($B \in \mathbb{R}^{d_o \times r}, A \in \mathbb{R}^{r \times d_i}, r \le R$) under a fixed total rank cap $R$ and directly optimize the \emph{next total adapter} $Z = B^+ A^+$ with $\operatorname{rank}(Z) \le R$. Although $\operatorname{rank}(M), \operatorname{rank}(Z) \le R$, the resulting update $D = Z - M$ can attain rank up to $2R$, permitting joint retention, reorganization, and safe reuse of historical output directions.

Let $f(M)$ denote the current-task objective with gradient $G = \nabla f(M)$. Given a positive semidefinite majorant $\bar{\Sigma} \succeq \Sigma$ (or its empirical counterpart in Section~\ref{sec:certificates}) with certified drift $v(D) = v_{\bar{\Sigma}}(D)$, we define the quadratic loss majorizer and risk-penalized surrogate for $L > 0$ and $\lambda \ge 0$:
\begin{align}
  q(D) &= \langle G, D \rangle + \frac{L}{2}\|D\|_F^2, \label{eq:quad_majorizer}\\
  \Phi_\lambda(Z) &= q(Z - M) + \frac{\lambda}{2} v(Z - M). \label{eq:penalized_surrogate}
\end{align}
RSR-LoRA updates the adapter by minimizing $\Phi_\lambda(Z)$ over $\operatorname{rank}(Z) \le R$, where $L$ serves as a local quadratic curvature majorizer regulating step size and $\lambda$ controls the weight of historical functional-drift protection.

\subsection{Exact Joint Replacement and Strict Reuse Advantage}
\label{sec:joint_recycling}

Let $[T]_R$ denote any best rank-at-most-$R$ Frobenius approximation of $T$. Define the right-hand metric and whitened spectral target:
\begin{equation}
  C_\lambda = L I + \lambda \bar{\Sigma}, \qquad
  T_\lambda = M C_\lambda^{1/2} - G C_\lambda^{-1/2}.
  \label{eq:metric_target}
\end{equation}

\begin{theorem}[Exact replacement and comparator guarantee]
  \label{thm:exact_replacement}
  For every $M, G$, $\bar{\Sigma} \succeq 0$, $L > 0$, and $\lambda \ge 0$,
  \begin{equation}
    Z_\lambda = [T_\lambda]_R C_\lambda^{-1/2}
    \label{eq:closed_form}
  \end{equation}
  is a global minimizer of \eqref{eq:penalized_surrogate} over $\operatorname{rank}(Z) \le R$. For any same-rank comparator $Z_c$ with $\operatorname{rank}(Z_c) \le R$,
  \begin{align}
    &\Phi_\lambda(Z_c) - \Phi_\lambda(Z_\lambda) \nonumber\\
    &\quad = \frac{1}{2}\!\left(\|Z_c C_\lambda^{1/2} - T_\lambda\|_F^2 - \sum_{j > R} \sigma_j^2(T_\lambda)\right) \ge 0,
    \label{eq:comparator_gap}
  \end{align}
  with strict inequality precisely when $Z_c C_\lambda^{1/2}$ is not a best rank-$R$ approximation to $T_\lambda$.
\end{theorem}

Theorem~\ref{thm:exact_replacement} establishes that under the same rank cap $\operatorname{rank}(Z) \le R$ and shared local state $M, G, L, \lambda, \bar{\Sigma}$, the closed-form update~\eqref{eq:closed_form} is a global minimizer of the penalized quadratic surrogate $\Phi_\lambda(Z)$ (proof in Appendix~\ref{app:proofs}).

To establish a separation on the \emph{true} new-task loss, we analyze compatible tasks that share output directions across disjoint input supports.

\begin{figure*}[t]
  \centering
  \includegraphics[width=\textwidth]{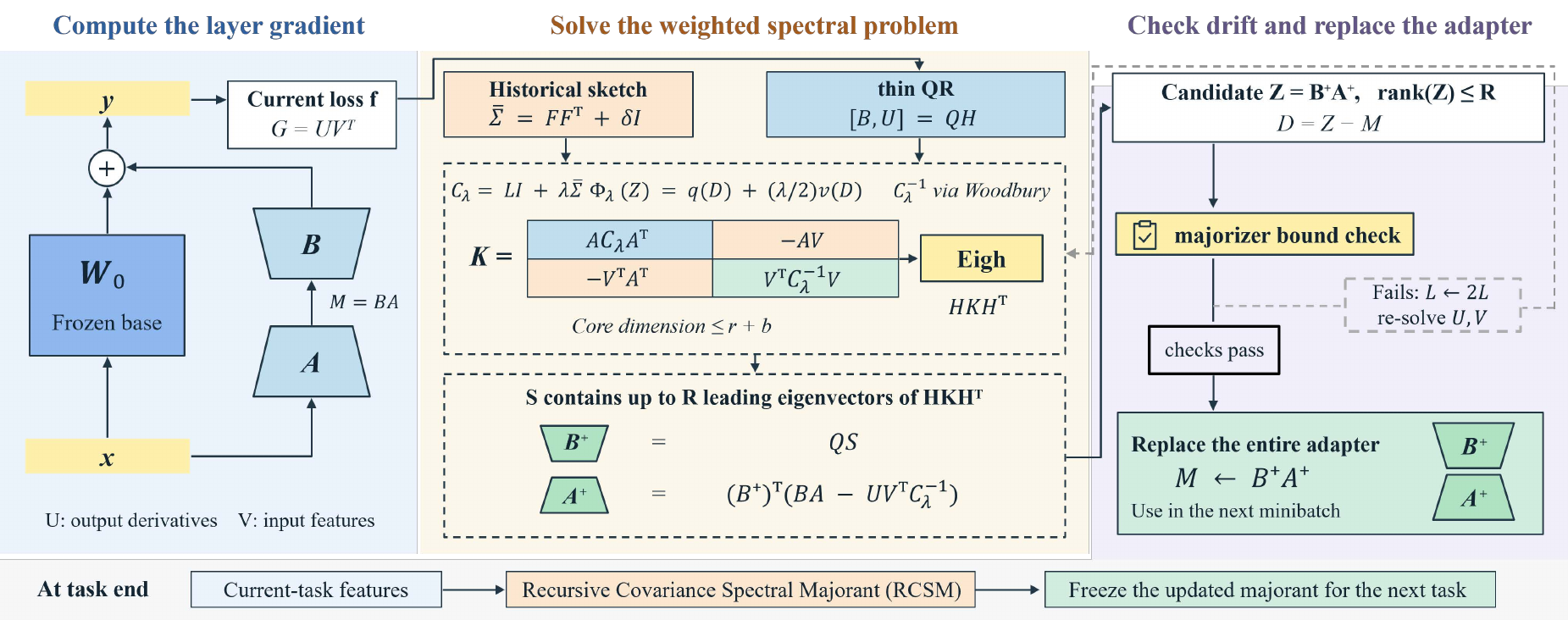}
  \caption{Overview of the proposed RSR-LoRA. In each minibatch, RSR-LoRA obtains factorized gradients in a single backward pass, computes a rank-constrained candidate via the exact structured spectral solver, and commits the shared adapter after transactional curvature verification. At each task boundary, the historical covariance majorant is updated in one pass via RCSM and frozen for subsequent tasks.}
  \label{fig:architecture}
\end{figure*}

\begin{theorem}[Reuse without historical drift]
  \label{thm:reuse}
  Let $P_o, P_n$ be orthogonal projections onto disjoint historical and new-task input subspaces ($P_o P_n = 0$), let $M = M P_o$ be the historical adapter with $\operatorname{rank}(M) \le R$, and let $N = N P_n \in \mathbb{R}^{d_o \times d_i}$ ($N \neq 0$) denote the target new-task adapter sharing the historical output subspace ($\operatorname{col}(N) \subseteq \operatorname{col}(M)$). For
  \begin{equation}
    f(Z) = \frac{1}{2}\|Z P_n - N\|_F^2, \qquad \bar{\Sigma} = P_o, \qquad L = 1,
    \label{eq:reuse_model}
  \end{equation}
  RSR returns $Z_\lambda = M + N$ for every finite $\lambda \ge 0$, achieving $f(Z_\lambda)=0$ and $v(Z_\lambda - M)=0$ with $\operatorname{rank}(Z_\lambda) \le R$. In contrast, every complement-constrained update $M + D$ with $U_o^\top D = 0$ (where $U_o$ spans $\operatorname{col}(M)$) satisfies
  \begin{equation}
    f(M + D) \ge \frac{1}{2}\|N\|_F^2 > 0.
    \label{eq:reuse_lower_bound}
  \end{equation}
\end{theorem}

Theorem~\ref{thm:reuse} demonstrates the advantage of input-conditioned protection: reusing historical output directions across disjoint input supports achieves zero new-task loss and zero drift without additional rank, whereas output-frozen updates incur a $\frac{1}{2}\|N\|_F^2$ lower bound. Even under an isotropic residual $\bar{\Sigma} = P_o + \delta I$ ($\delta > 0$), Corollary~\ref{cor:isotropic_reuse} in Appendix~\ref{app:proofs} illustrates that RSR retains a strict loss advantage $f(Z_\lambda) < \frac{1}{2}\|N\|_F^2$ with shrinkage $(1+\lambda\delta)^{-1}$.

\subsection{Historical-Risk Certificate and RCSM}
\label{sec:certificates}

To motivate penalizing $v(D)$ via a compact PSD majorant $\bar{\Sigma} \succeq \Sigma$, we link functional drift to historical task risk $\mathcal{R}(M) = \mathbb{E}[\ell((W_0 + M)x, y)]$. Assume $\ell$ is $\beta$-smooth in its first argument and satisfies the historical slope bound
\begin{equation}
  \mathbb{E}\|\nabla_z \ell((W_0 + M)x, y)\|_2^2 \le \alpha^2.
  \label{eq:slope_bound}
\end{equation}

\begin{theorem}[Historical-risk and cumulative-drift certificates]
  \label{thm:risk}
  If $\bar{\Sigma} \succeq \Sigma$, then every update $D$ satisfies
  \begin{equation}
    \mathcal{R}(M + D) - \mathcal{R}(M) \le \alpha\sqrt{v(D)} + \frac{\beta}{2} v(D).
    \label{eq:risk_cert}
  \end{equation}
  For a sequence $D_1, \dots, D_J$ under the same feature map and majorant with $v(D_j) \le \epsilon_j$,
  \begin{equation}
    v_\Sigma\!\left(\sum_{j=1}^J D_j\right) \le \left(\sum_{j=1}^J \sqrt{\epsilon_j}\right)^2.
    \label{eq:cumulative_drift}
  \end{equation}
\end{theorem}

\textbf{Task-level protection.} The bound in~\eqref{eq:cumulative_drift} can grow with the number of updates. Theorems~\ref{thm:anchor_drift} and~\ref{thm:anchor_risk} in Appendix~\ref{app:task_anchor} show that anchoring the penalty in~\eqref{eq:penalized_surrogate} at the start of the task yields uniform bounds on drift and historical risk increase. These bounds hold for any number of steps under exact majorization of a fixed objective with fixed historical features.

\textbf{Recursive Covariance Spectral Majorant (RCSM).} Theorem~\ref{thm:risk} shows that any PSD majorant $\bar{\Sigma} \succeq \Sigma$ uniformly certifies historical-risk increments. Without storing past features, RCSM maintains a compact low-rank-plus-isotropic majorant $\bar{\Sigma}_t = F_t F_t^\top + \delta_t I$ in $O(d_i s)$ memory per layer: at each task boundary, it merges the current empirical second moment with the prior majorant and absorbs the truncated spectral tail into $\delta_t I$, deterministically certifying $\bar{\Sigma}_t \succeq \hat{\Sigma}_t$ and $v_{\hat{\Sigma}_t}(D) \le v_{\bar{\Sigma}_t}(D)$ for every update $D$. Detals are in Appendices~\ref{app:rcsm_impl}. Additional theoretical guarantees are deferred to Appendix~\ref{app:proofs}.


\section{Algorithm and Efficient Implementation}
\label{sec:algorithm}

Inspired by the theoretical analysis in Section~\ref{sec:theory}, we develop a structured spectral solver for efficient low-rank adapter replacement, as illustrated in Figure~\ref{fig:architecture}. The overall continual learning procedure is summarized in Algorithm~\ref{alg:rsr_lifecycle}, with implementation details provided in Appendix~\ref{app:details}.

\subsection{Exact Structured Spectral Solver}
\label{sec:small_core}

For a linear layer and $b$ contributing examples, the gradient admits the factored form $G = U V^\top$, where $U$ collects output derivatives and $V$ collects input features

Compute a thin QR factorization $[B, U] = Q H$. The covariance of the whitened target $T_\lambda$ in~\eqref{eq:metric_target} is represented exactly by
\begin{align}
  K &= \begin{bmatrix} A C_\lambda A^\top & -A V \\ -V^\top A^\top & V^\top C_\lambda^{-1} V \end{bmatrix}, \label{eq:core_matrix}\\
  T_\lambda T_\lambda^\top &= Q (H K H^\top) Q^\top. \label{eq:whitened_cov}
\end{align}
Let $S_R$ denote the leading $R$ eigenvectors of $H K H^\top$ and set $B^+ = Q S_R$. The right factor is recovered directly as
\begin{equation}
  A^+ = (B^+)^\top B A - (B^+)^\top U V^\top C_\lambda^{-1}.
  \label{eq:left_recovery}
\end{equation}
In exact arithmetic, $B^+ A^+$ equals~\eqref{eq:closed_form}, with the negative cross blocks in~\eqref{eq:core_matrix} capturing the joint interaction between historical energy and new gradients. For a stored metric $\bar{\Sigma} = F F^\top + \delta I$ ($F \in \mathbb{R}^{d_i \times s}, \delta \ge 0$) and $a = L + \lambda \delta$, Woodbury avoids inverting dense $C_\lambda$:
\begin{equation}
  C_\lambda^{-1} = a^{-1} I - \frac{\lambda}{a^2} F \!\left(I + \frac{\lambda}{a} F^\top F\right)^{-1} F^\top.
  \label{eq:woodbury}
\end{equation}

Although the structured formulation reduces the problem to low-rank factors, the resulting matrix operations remain computationally demanding. Therefore we employ additional acceleration and numerical stabilization techniques detailed in Appendices~\ref{app:acceleration}--\ref{app:mixed_precision}.

\subsection{Fixed Risk Weight and Transactional Curvature Backtracking}
\label{sec:lambda_L_selection}

For computational efficiency, RSR-LoRA fixes the protection weight $\lambda$ per task and backtracks only the local curvature $L$ within each minibatch, avoiding per-step search over $\lambda$. Whenever evaluating the certified drift $v(D) = \operatorname{tr}(D \bar{\Sigma} D^\top)$, we compute a thin QR factorization $[B^+, B] = Q_D H_D$ and evaluate norms solely on $H_D [A^+; -A]$ and its product with $F$ to prevent catastrophic cancellation.

For each minibatch, we fix the batch, random state, and classifier head, perform a single backward pass to cache $(U_\ell, V_\ell)$ across all adapted layers and release the computation graph. Starting from a fixed per-batch curvature $L_0$, we generate candidates $\{(B_\ell^+, A_\ell^+)\}$ via Section~\ref{sec:small_core}, apply numerical validation safeguards detailed in Appendix~\ref{app:mixed_precision} and execute a joint trial forward pass to verify the same-batch majorizer bound:
\begin{equation}
  f_{\text{trial}} - f_{\text{base}} - \sum_{\ell} q_\ell(D_\ell)
  \le \epsilon_{\text{loss}} + \epsilon_{\text{rel}} \max\!\big(1, |f_{\text{base}}|, |f_{\text{trial}}|\big),
  \label{eq:backtrack_check}
\end{equation}
with $\epsilon_{\text{loss}} = 10^{-7}$ and $\epsilon_{\text{rel}} = 0$. Only a violation of~\eqref{eq:backtrack_check} doubles $L$. Once accepted, all layers atomically commit $M_\ell \leftarrow B_\ell^+ A_\ell^+$, after which the active classifier head takes one SGD step using the cached base-point gradient. Details are in Appendix~\ref{app:transaction}.

\subsection{Overall Continual Learning Pipeline}
\label{sec:pipeline}

\begin{algorithm}[t]
\caption{RSR-LoRA for Continual Learning}
\label{alg:rsr_lifecycle}
\begin{algorithmic}[1]
\REQUIRE Pretrained weights $W_0$, task sequence $\{\mathcal{D}_t\}_{t=1}^{T}$, rank budget $R$, risk weight $\lambda$, initial curvature $L_0$ and sketch width $s$.
\ENSURE Merged weights $W_{\mathrm{mrg}}$ and classifier $\mathcal{H}$.


\FOR{$t=1,\ldots,T$}
    \STATE Freeze a teacher snapshot and expand $\mathcal{H}$ with $\mathcal{H}_t$.

    \STATE \textbf{Spectral recycling}
    \FOR{each minibatch $\mathcal{B}$ of task $t$}
        \STATE Compute loss~\eqref{eq:kd_loss} and cache $G_\ell=U_\ell V_\ell^\top$ via one backward pass.
        \STATE Set $L\leftarrow L_0$.
        \REPEAT
            \FOR{each adapted layer $\ell$}
                \STATE $Z_\ell\leftarrow [T_\ell]_R C_\ell^{-1/2}$ via ~\eqref{eq:closed_form} and Section~\ref{sec:small_core}.
            \ENDFOR
            \STATE Verify~\eqref{eq:backtrack_check} by a joint trial forward pass.
            \STATE If violated, set $L\leftarrow2L$.
        \UNTIL{the majorization condition is satisfied}
        \STATE Jointly commit $M_\ell\leftarrow Z_\ell$ for all layers.
        \STATE Update $\mathcal{H}_t$ via SGD.
    \ENDFOR

    \STATE \textbf{Post-task consolidation}
    \STATE Align $\mathcal{H}$ using synthetic features.
    \STATE Update and freeze $\bar{\Sigma}_\ell$ via single-pass RCSM.
\ENDFOR

\STATE Merge $W_{\mathrm{mrg},\ell} \leftarrow W_{0,\ell}+M_\ell$ for all adapted layers.
\end{algorithmic}
\end{algorithm}

The continual training pipeline is summarized in Algorithm~\ref{alg:rsr_lifecycle}. For each adapted linear layer with frozen base weight $W_0$, RSR-LoRA maintains a single zero-initialized low-rank buffer $(B, A)$ of fixed rank capacity $R$ and active width $r \le R$:
\begin{equation}
  Y = X W_0^\top + b + X A_{:r}^\top B_{:,:r}^\top, \qquad
  W_{\mathrm{mrg}} = W_0 + B_{:,:r} A_{:r}.
  \label{eq:mergeable_adapter}
\end{equation}
In-place spectral replacement maintains a fixed adapter capacity across tasks and enables direct merging into $W_0$ at deployment. For each task, RSR-LoRA snapshots the previous adapters and appends a bias-free cosine classifier block, keeping the backbone, previous classifiers, and historical metrics frozen. Each minibatch updates the shared adapters via spectral replacement and curvature backtracking im Sections~\ref{sec:small_core} and~\ref{sec:lambda_L_selection}, while SGD optimizes the active classifier. After classifier alignment, RCSM updates the historical metrics in a single pass over current-task features, as detailed in Appendix~\ref{app:rcsm_impl}.

\begin{table*}[t]
  \caption{Last-Acc and Inc-Acc (\%) on 10-task class-incremental learning benchmarks with ViT-B/16-IN21K.}
  \label{tab:cil_10task}
  \begin{center}
  \begin{small}
  \resizebox{\textwidth}{!}{%
  \setlength{\tabcolsep}{4pt}
  \begin{tabular}{lccccccccc}
    \toprule
     & & \multicolumn{2}{c}{ImageNet-R} & \multicolumn{2}{c}{CIFAR-100} & \multicolumn{2}{c}{CUB-200} & \multicolumn{2}{c}{Cars-196} \\
    \cmidrule(lr){3-4}\cmidrule(lr){5-6}\cmidrule(lr){7-8}\cmidrule(lr){9-10}
    Method & Params$^\dagger$ (M) & Last-Acc & Inc-Acc & Last-Acc & Inc-Acc & Last-Acc & Inc-Acc & Last-Acc & Inc-Acc \\
    \midrule
    \rowcolor{gray!12}
    \emph{Joint Training} & -- & 85.27 & -- & 93.27 & -- & 89.90 & -- & 83.86 & -- \\
    \midrule
    SLCA \citep{zhang2023slca} & 85.80 & 78.87 & 83.16 & 90.42 & 94.11 & 86.35 & 92.00 & 64.95 & 75.91 \\
    RanPAC \citep{mcdonnell2023ranpac} & 3.84 & 76.22 & 81.94 & 91.68 & 94.96 & 88.59 & 92.40 & 52.46 & 63.01 \\
    SSIAT \citep{tan2024semantically} & 1.19 & 79.67 & 84.22 & 91.79 & 94.72 & \underline{89.33} & \textbf{93.23} & 62.33 & 69.93 \\
    EASE \citep{zhou2024expandable} & 11.90 & 76.10 & 81.83 & 87.80 & 92.41 & 86.64 & 91.34 & 27.36 & 38.78 \\
    BiLoRA \citep{zhu2025bilora} & 0.72 & 71.55 & 77.09 & 85.60 & 90.89 & 70.35 & 82.22 & 31.80 & 47.22 \\
    MOS \citep{sun2025mos} & 3.04 & 77.47 & 82.52 & 91.75 & 94.75 & 89.25 & 92.89 & 61.16 & 69.65 \\
    TUNA \citep{wang2025integrating} & 3.35 & 80.22 & 85.08 & 91.67 & \underline{94.97} & 87.69 & 92.11 & 63.65 & 72.75 \\
    $\text{E}^2$-LoRA \citep{li2026energy} & 226.49 & \underline{81.85} & \underline{86.29} & \underline{91.92} & 94.96 & 88.71 & 92.89 & \underline{76.18} & \underline{81.80} \\
    \rowcolor{blue!7}
    \textbf{RSR-LoRA (Ours)} & \textbf{1.33/2.65} & \textbf{82.73} & \textbf{86.82} & \textbf{92.08} & \textbf{95.05} & \textbf{90.02} & \underline{93.20} & \textbf{77.85} & \textbf{84.65} \\
    \bottomrule
  \end{tabular}}
  \end{small}
  \end{center}
\end{table*}

\begin{figure*}[t]
  \centering
  \includegraphics[width=\textwidth]{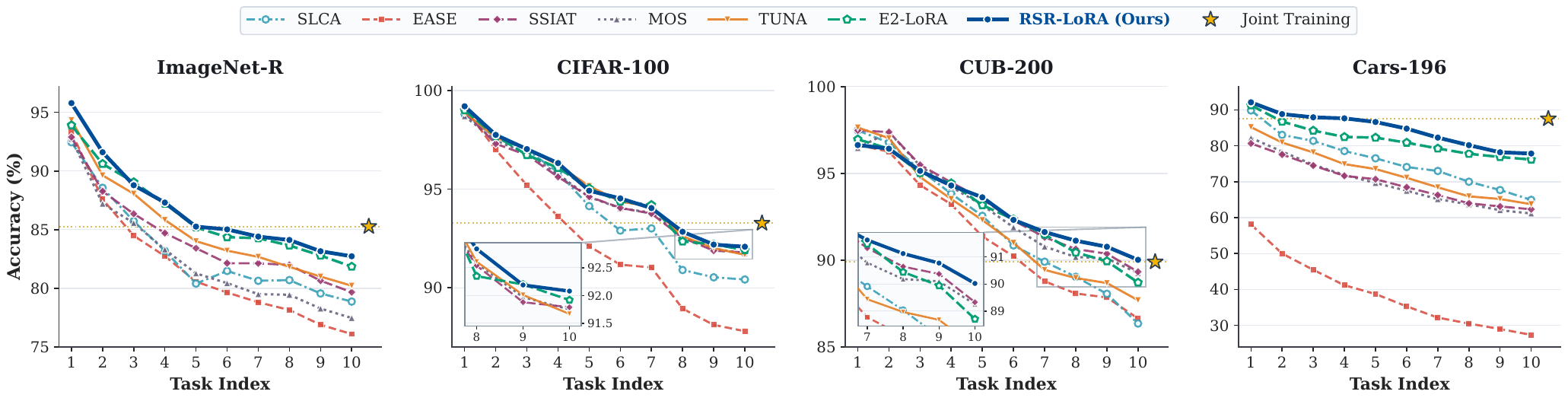}
  \caption{Evolution of accuracy across sequential tasks with ViT-B/16-IN21K as the pre-trained backbone.}
  \label{fig:acc_evolution}
\end{figure*}

\textbf{Self-distillation.} Following standard continual learning practice \citep{li2017learning,li2026energy}, for $t > 0$ we apply self-distillation from the frozen boundary snapshot to mitigate forgetting. With $K$ previously seen classes, frozen teacher logits $\ell^{\text{old}}$, and distillation temperature $T_{\mathrm{KD}} = 2$, each minibatch minimizes
\begin{align}
  \mathcal{L} &= \mathrm{CE}(\ell_{K:}, y{-}K) \nonumber\\
  &\quad + \tfrac{T_{\mathrm{KD}}^2}{4}\mathrm{KL}\!\big(\sigma(\ell^{\text{old}}_{:K}/T_{\mathrm{KD}})\,\|\,\sigma(\ell_{:K}/T_{\mathrm{KD}})\big).
  \label{eq:kd_loss}
\end{align}

\textbf{Classifier alignment.} As the shared adapter evolves across tasks, historical class representations may shift, introducing classification bias in the absence of raw exemplars. Following prior approaches~\cite{tan2024semantically}, we employ exemplar-free post-task classifier alignment with semantic-shift compensation. Historical class means are adjusted using paired features extracted before and after adaptation and Gaussian prototypes are subsequently sampled to recalibrate the classifier across all seen classes. Implementation details are provided in Appendix~\ref{app:head_ca}.


\section{Experiments}
\label{sec:experiments}

\subsection{Experimental Setup}
\label{sec:exp_setup}

\textbf{Datasets.} Following \cite{li2026energy}, we conduct comprehensive experiments on four widely-used class-incremental learning benchmarks: ImageNet-R \cite{hendrycks2021many}, CIFAR-100 \cite{krizhevsky2009learning}, CUB-200 \cite{wah2011caltech} and Cars-196 \cite{krause20133d}. Following \cite{zhang2023slca}, we split each dataset into 10 sequential tasks. We also conduct experiments on two domain-incremental learning benchmarks, Office-Home \cite{venkateswara2017deep} and DomainNet \cite{peng2019moment}.

\textbf{Evaluation Metrics.} We adopt standard continual learning metrics to evaluate both stability and plasticity. \emph{Last-Accuracy} (Last-Acc) measures the final Top-1 accuracy across all seen classes after learning the last task $T$, reflecting overall retention. \emph{Incremental Accuracy} (Inc-Acc) computes the average accuracy across all incremental stages as $\frac{1}{T}\sum_{t=1}^{T} A_t$, where $A_t$ denotes the Top-1 accuracy after learning task $t$. For controlled ablations, we additionally report average forgetting, computed as the mean difference between each previous task's highest observed accuracy and its final accuracy.

\begin{table*}[t]
  \caption{Last-Acc and Inc-Acc (\%) on long-term class-incremental learning benchmarks with ViT-B/16-IN21K.}
  \label{tab:cil_long}
  \begin{center}
  \begin{small}
  \resizebox{\textwidth}{!}{%
  \setlength{\tabcolsep}{4.5pt}
  \begin{tabular}{lcccccccc}
    \toprule
    & \multicolumn{2}{c}{ImageNet-R 20 tasks} & \multicolumn{2}{c}{ImageNet-R 50 tasks} & \multicolumn{2}{c}{CIFAR-100 20 tasks} & \multicolumn{2}{c}{CIFAR-100 50 tasks} \\
    \cmidrule(lr){2-3}\cmidrule(lr){4-5}\cmidrule(lr){6-7}\cmidrule(lr){8-9}
    Method & Last-Acc & Inc-Acc & Last-Acc & Inc-Acc & Last-Acc & Inc-Acc & Last-Acc & Inc-Acc \\
    \midrule
    \rowcolor{gray!12}
    \emph{Joint Training} & 85.27 & -- & 85.27 & -- & 93.27 & -- & 93.27 & -- \\
    \midrule
    SLCA \citep{zhang2023slca} & 76.82 & 81.99 & 72.73 & 78.13 & 86.38 & 92.13 & 80.48 & 90.10 \\
    RanPAC \citep{mcdonnell2023ranpac} & 71.52 & 77.07 & 68.27 & 74.85 & 90.16 & 94.05 & 88.59 & 92.92 \\
    SSIAT \citep{tan2024semantically} & 78.27 & 82.51 & 77.17 & 80.87 & 90.86 & 94.52 & 89.01 & 93.05 \\
    EASE \citep{zhou2024expandable} & 74.45 & 81.05 & 68.43 & 76.38 & 85.95 & 91.73 & 74.44 & 84.39 \\
    BiLoRA \citep{zhu2025bilora} & 66.42 & 73.19 & 52.93 & 58.89 & 77.20 & 86.83 & 46.16 & 59.66 \\
    MOS \citep{sun2025mos} & 74.35 & 80.20 & 66.47 & 74.95 & 89.47 & 93.21 & 87.19 & 92.24 \\
    TUNA \citep{wang2025integrating} & 78.05 & 82.37 & 76.03 & 80.65 & \underline{91.31} & \textbf{94.76} & \underline{89.91} & \underline{93.74} \\
    $\text{E}^2$-LoRA \citep{li2026energy} & \underline{81.15} & \underline{85.44} & \underline{77.33} & \underline{82.47} & 90.91 & 94.37 & 89.88 & 93.45 \\
    \rowcolor{blue!7}
    \textbf{RSR-LoRA (Ours)} & \textbf{81.50} & \textbf{86.05} & \textbf{79.83} & \textbf{84.09} & \textbf{91.59} & \underline{94.59} & \textbf{90.53} & \textbf{93.82} \\
    \bottomrule
  \end{tabular}}
  \end{small}
  \end{center}
\end{table*}

\begin{table}[t]
  \caption{Last-Acc and Inc-Acc (\%) on domain-incremental learning benchmarks with ViT-B/16-IN21K.}
  \label{tab:dil}
  \begin{center}
  \begin{small}
  \resizebox{\columnwidth}{!}{%
  \setlength{\tabcolsep}{3.5pt}
  \begin{tabular}{clcc}
    \toprule
    DS & Method & Last-Acc & Inc-Acc \\
    \midrule
    \multirow{8}{*}{\rotatebox[origin=c]{90}{Office-Home}}
      & MEMO \citep{zhou2022model} & 79.08 & 77.34 \\
      & RanPAC \citep{mcdonnell2023ranpac} & 78.07 & 73.18 \\
      & EASE \citep{zhou2024expandable} & 70.93 & 65.90 \\
      & SimpleCIL \citep{zhou2025revisiting} & 63.95 & 60.83 \\
      & DCE \citep{li2025addressing} & 83.84 & 80.35 \\
      & DUCT \citep{zhou2025dual} & 87.73 & 83.82 \\
      & $\text{E}^2$-LoRA \citep{li2026energy} & \underline{89.14} & \underline{86.46} \\
      & \cellcolor{blue!10}\textbf{RSR-LoRA (Ours)} & \cellcolor{blue!10}\textbf{89.96} & \cellcolor{blue!10}\textbf{87.54} \\
    \midrule
    \multirow{8}{*}{\rotatebox[origin=c]{90}{DomainNet}}
      & MEMO \citep{zhou2022model} & 57.36 & 59.05 \\
      & RanPAC \citep{mcdonnell2023ranpac} & 63.49 & 63.52 \\
      & EASE \citep{zhou2024expandable} & 45.11 & 49.57 \\
      & SimpleCIL \citep{zhou2025revisiting} & 28.54 & 26.95 \\
      & DCE \citep{li2025addressing} & 67.01 & 65.17 \\
      & DUCT \citep{zhou2025dual} & 56.17 & 51.72 \\
      & $\text{E}^2$-LoRA \citep{li2026energy} & \textbf{73.51} & \textbf{72.21} \\
      & \cellcolor{blue!10}\textbf{RSR-LoRA (Ours)} & \cellcolor{blue!10}\underline{68.71} & \cellcolor{blue!10}\underline{70.14} \\
    \bottomrule
  \end{tabular}}
  \end{small}
  \end{center}
\end{table}

\begin{table}[t]
  \caption{Core mechanism ablation on 10-task CIFAR-100 ($R=16$) and ImageNet-R ($R=32$) without classifier alignment.}
  \label{tab:ablation_core}
  \begin{center}
  \begin{small}
  \resizebox{\columnwidth}{!}{%
  \setlength{\tabcolsep}{3.5pt}
  \begin{tabular}{lcccc}
    \toprule
     & \multicolumn{2}{c}{CIFAR-100} & \multicolumn{2}{c}{ImageNet-R} \\
    \cmidrule(lr){2-3}\cmidrule(lr){4-5}
    Method & Last-Acc & Fgt & Last-Acc & Fgt \\
    \midrule
    Shared-SGD & 88.58 & 3.21 & 75.87 & 3.43 \\
    Spectral-Only & 88.88 & 5.21 & 77.83 & 8.27 \\
    Frozen-Output & 88.72 & 5.31 & 76.78 & 9.55 \\
    Frozen-Output + Risk & 88.62 & 4.82 & 77.87 & 5.90 \\
    RSR-LoRA & 89.09 & 4.38 & 78.57 & 5.26 \\
    \bottomrule
  \end{tabular}}
  \end{small}
  \end{center}
\end{table}

\textbf{Implementation Details.} We adopt ViT-B/16 pretrained on ImageNet-21K as the frozen backbone and inject unit-scale mergeable adapters into all 12 QKV and MLP FC1 layers, totaling 24 adapted layers. The classification head is optimized with SGD at a learning rate of 0.01 under a MultiStep schedule using a batch size of 64, followed by 3 epochs of post-task classifier alignment. For RSR-LoRA, we set the RCSM sketch width to $s = 32$ and the self-distillation temperature to $T_{\mathrm{KD}} = 2$, with per-benchmark rank capacity $R$, initial curvature $L_0$, and protection weight $\lambda$ detailed in Appendix~\ref{app:hyperparams}. Following the standard benchmark setting of \cite{zhou2023pycil}, we fix the random seed to 1993 across all experiments. To isolate the contribution of the adapter update mechanism, controlled ablations employ a unified linear classifier without classifier alignment.

\subsection{Main Results}
\label{sec:exp_main}

\textbf{10-Task Class-Incremental Learning.} Table~\ref{tab:cil_10task} and Figure~\ref{fig:acc_evolution} compare RSR-LoRA against existing baselines across four 10-task CIL benchmarks. RSR-LoRA achieves the highest Last-Acc among the evaluated continual learning methods on all four datasets and the highest Inc-Acc on three of them. Remarkably, RSR-LoRA attains 90.02\% Last-Acc on CUB-200, exceeding the 89.90\% joint training reference. On more challenging benchmarks such as Cars-196, RSR-LoRA reaches 77.85\% Last-Acc, substantially narrowing the gap to Joint Training compared to prior arts like $\text{E}^2$-LoRA (76.18\%). Moreover, RSR-LoRA achieves these gains with only 1.33M--2.65M fixed adapter parameters, which is substantially smaller than prior arts like $\text{E}^2$-LoRA (226.49M). These results show that competitive continual adaptation can be achieved with a single mergeable adapter containing only 1.33M--2.65M coefficients across these settings.

\textbf{Domain-Incremental Learning Results.} Table~\ref{tab:dil} reports domain-incremental learning performance on two widely used benchmarks, Office-Home and DomainNet. RSR-LoRA achieves the best accuracy on Office-Home and ranks second overall on DomainNet while outperforming all other baselines. These results demonstrate that input-conditioned spectral recycling effectively controls cross-domain functional drift and enables robust continual adaptation.

\begin{figure*}[t]
  \centering
  \includegraphics[width=\textwidth]{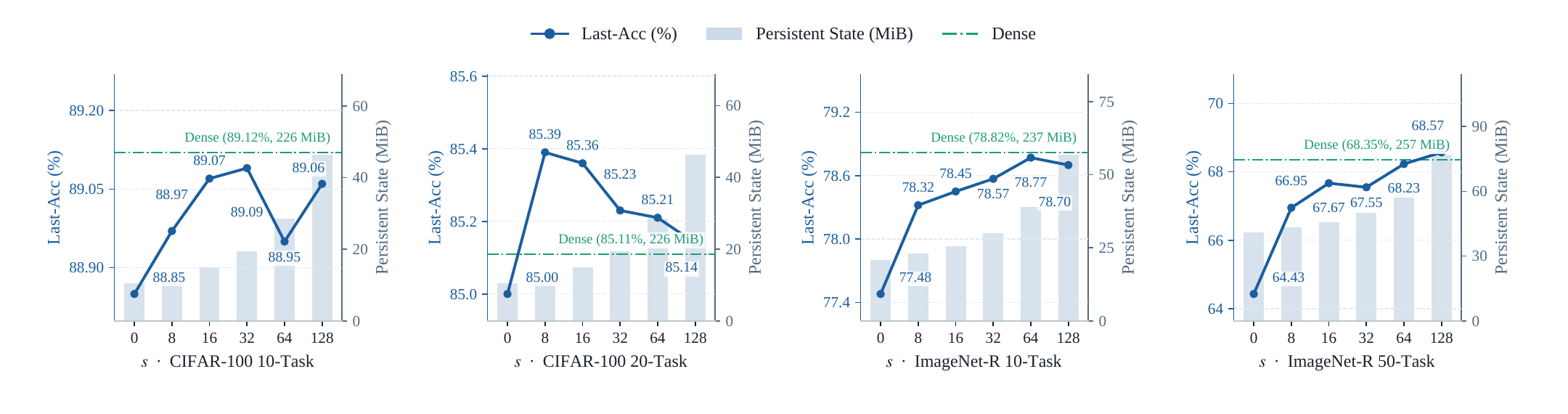}
  \caption{Sensitivity to RCSM sketch width $s$ compared against full-rank Dense covariance across four benchmark regimes.}
  \label{fig:sensitivity_sketch}
\end{figure*}

\begin{table}[t]
  \caption{Controlled synthetic subspace verification with two noiseless tasks and $R=8$.}
  \label{tab:ablation_synthetic}
  \begin{center}
  \begin{small}
  \resizebox{\columnwidth}{!}{%
  \setlength{\tabcolsep}{4pt}
  \begin{tabular}{clcc}
    \toprule
    Scen. & Method & New MSE ($\downarrow$) & Drift ($\downarrow$) \\
    \midrule
    \multirow{4}{*}{S1}
      & Shared-SGD & 8.35e-5  & 5.37e-3 \\
      & Spectral-Only & 7.13e-32 & 2.81e-30 \\
      & Frozen-Output & 4.55e-2  & 1.14e-2 \\
      & RSR-LoRA      & 2.59e-31 & 1.49e-28 \\
    \midrule
    \multirow{4}{*}{S2}
      & Shared-SGD    & 4.51e-3  & 8.00e-2 \\
      & Spectral-Only & 1.14e-2  & 1.14e-2 \\
      & Frozen-Output & 1.14e-2  & 1.14e-2 \\
      & RSR-LoRA      & 4.09e-2  & 9.87e-4 \\
    \midrule
    \multirow{4}{*}{S3}
      & Shared-SGD    & 5.83e-6  & 7.60e-3 \\
      & Spectral-Only & 6.47e-32 & 2.41e-3 \\
      & Frozen-Output & 3.90e-3  & 8.50e-3 \\
      & RSR-LoRA      & 4.38e-19 & 8.34e-5 \\
    \midrule
    \multirow{4}{*}{S4}
      & Shared-SGD    & 6.20e-4  & 7.49e-2 \\
      & Spectral-Only & 8.21e-32 & 6.59e-2 \\
      & Frozen-Output & 1.33e-1  & 8.50e-3 \\
      & RSR-LoRA      & 1.03e-17 & 2.25e-3 \\
    \bottomrule
  \end{tabular}}
  \end{small}
  \end{center}
\end{table}

\textbf{Long-Term Continual Learning.} To further evaluate scalability, Table~\ref{tab:cil_long} summarizes performance under more challenging long-horizon settings with 20 and 50 sequential tasks. As the number of tasks grows, most baselines suffer severe performance degradation due to accumulated cross-task interference and capacity saturation. In contrast, RSR-LoRA maintains highly stable and superior accuracy even in the 50-task regime. Specifically, on 50-task ImageNet-R, RSR-LoRA reaches 79.83\% Last-Acc, outperforming its closest competitor $\text{E}^2$-LoRA by 2.50 percentage points. Similarly, on 50-task CIFAR-100, RSR-LoRA sustains a robust Last-Acc of 90.53\%, while requiring only 1.33M--5.31M fixed adapter parameters compared with 226.49M for $\text{E}^2$-LoRA. These results demonstrate that a fixed-capacity adapter can sustain competitive performance over extended task sequences without accumulating additional task-specific adapter coefficients.

\subsection{Ablation and Analysis}
\label{sec:exp_ablation}

\textbf{Ablation Study.} We conduct ablation experiments to validate our exact spectral solver, historical output-direction reuse and RCSM-based functional-drift control, with results summarized in Table~\ref{tab:ablation_core}. Specifically, we evaluate RSR-LoRA against Shared-SGD, Spectral-Only, Frozen-Output and Frozen-Output + Risk under an identical continual learning setting without classifier alignment. Although Shared-SGD attains the lowest forgetting, RSR-LoRA achieves the highest Last-Acc on both benchmarks, reflecting higher plasticity from exact spectral solving. It also outperforms the output-frozen variants in both accuracy and forgetting, supporting output-direction reuse over subspace freezing. Moreover, reduced forgetting over Spectral-Only validates RCSM-based drift control.

\textbf{Controlled Synthetic Subspace Verification.} Table~\ref{tab:ablation_synthetic} reports the two-task results at $R=8$, with extended experiments across rank budgets ($R\in\{8,16,32\}$), noise levels and task counts provided in Appendix~\ref{app:ablation_b1_ext}. With disjoint inputs and shared outputs (S1), RSR-LoRA and Spectral-Only fit the new task with negligible drift. Even at $R=16$, where Frozen-Output can retain all eight historical directions, its new-task MSE remains $5.68\times10^{-2}$, consistent with Theorem~3.2. In contrast, with orthogonal outputs (S2), increasing $R$ from 8 to the joint rank of 16 reduces RSR-LoRA's MSE from $4.09\times10^{-2}$ to $3.50\times10^{-31}$. For overlapping inputs with compatible (S3) or conflicting (S4) targets, RSR-LoRA reduces drift relative to Spectral-Only at $R=8$, with a particularly pronounced reduction from $6.59\times10^{-2}$ to $2.25\times10^{-3}$ in S4.

\textbf{Sensitivity to RCSM Sketch Width $s$.} Figure~\ref{fig:sensitivity_sketch} examines the effect of directional covariance information and its storage cost. At the default width $s=32$, RCSM improves Last-Acc over its isotropic counterpart ($s=0$) across all four settings, with gains ranging from 0.23 to 3.12 percentage points. These gains are accompanied by a modest increase in measured forgetting, reflecting the interaction between directional protection and adaptation. Compared with Dense covariance, the default RCSM configuration achieves Last-Acc differences ranging from $-0.80$ to $+0.12$ percentage points while substantially reducing persistent storage. Increasing the sketch width further improves performance in some settings. For example, on 50-task ImageNet-R, $s=128$ achieves 68.57\% Last-Acc with 77.10 MiB of persistent state, compared with 68.35\% and 257.10 MiB for Dense. These results illustrate the tunable trade-off between covariance representation and storage. More results are in Appendix~\ref{app:ablations}.

\section{Conclusion}
\label{sec:conclusion}

We presented RSR-LoRA, a continual low-rank adaptation framework that balances historical knowledge retention and new-task adaptation under a fixed rank budget. Its covariance-weighted formulation admits a closed-form global minimizer of the local surrogate and enables historical output-direction reuse. We established a theoretical advantage over output-subspace freezing under compatible task structures and introduced RCSM to maintain compact historical statistics with certified empirical drift bounds. An algebraically exact structured solver facilitates practical implementation. Experiments demonstrate strong class-incremental and competitive domain-incremental performance with a single fixed-capacity adapter, highlighting input-conditioned functional drift as a principled criterion for managing limited adaptation capacity.



\bibliography{example_paper}
\bibliographystyle{icml2027}

\newpage
\appendix
\onecolumn

\section{Complete Mathematical Proofs and Practical Corollaries}
\label{app:proofs}

\subsection{Proof of Theorem~\ref{thm:exact_replacement}}
\begin{proof}
Since $L>0$ and $\bar{\Sigma}\succeq0$, the metric $C_\lambda=LI+\lambda\bar{\Sigma}$ is positive definite.
Completing the square in~\eqref{eq:penalized_surrogate} gives
\begin{align}
  \Phi_\lambda(Z) &= \langle G, Z - M \rangle + \frac{1}{2}\operatorname{tr}\!\big((Z - M) C_\lambda (Z - M)^\top\big) \nonumber\\
  &= \frac{1}{2}\|(Z - M) C_\lambda^{1/2} + G C_\lambda^{-1/2}\|_F^2 - \frac{1}{2}\|G C_\lambda^{-1/2}\|_F^2 \nonumber\\
  &= \frac{1}{2}\|Z C_\lambda^{1/2} - T_\lambda\|_F^2 - \frac{1}{2}\|G C_\lambda^{-1/2}\|_F^2.
  \label{eq:complete_square}
\end{align}
The change of variables $Y=ZC_\lambda^{1/2}$ is invertible and preserves rank. Hence the remaining minimization is a best low-rank approximation problem. By the Eckart--Young theorem \citep{eckart1936approximation},
\[
  \min_{\operatorname{rank}(Y)\le R}\|Y-T_\lambda\|_F^2
  =\|[T_\lambda]_R-T_\lambda\|_F^2
  =\sum_{j>R}\sigma_j^2(T_\lambda).
\]
Any best approximation is admissible, including when the singular values tie at the cutoff. Inverting the change of variables gives
\[
  Z_\lambda=[T_\lambda]_R C_\lambda^{-1/2}.
\]
For any feasible $Z_c$, subtracting the two instances of~\eqref{eq:complete_square} cancels the constant term and yields
\[
  \Phi_\lambda(Z_c)-\Phi_\lambda(Z_\lambda)
  =\frac12\left(\|Z_c C_\lambda^{1/2}-T_\lambda\|_F^2
                -\sum_{j>R}\sigma_j^2(T_\lambda)\right)\ge0.
\]
Equality holds precisely when $Z_c C_\lambda^{1/2}$ is a best rank-at-most-$R$ approximation to $T_\lambda$.
\end{proof}

\subsection{Proof of Theorem~\ref{thm:reuse} and Isotropic-Residual Corollary}
\begin{proof}
Since $M=MP_o$, $N=NP_n$, and $P_oP_n=0$, we have $MP_n=NP_o=0$. The gradient of~\eqref{eq:reuse_model} at $M$ is therefore
\[
  G=(MP_n-N)P_n=-N.
\]
The metric $C_\lambda=I+\lambda P_o$ acts by $1+\lambda$ on $\operatorname{col}(P_o)$ and by $1$ on its orthogonal complement. Thus
\[
  MC_\lambda^{1/2}=\sqrt{1+\lambda}\,M,\qquad NC_\lambda^{-1/2}=N.
\]
Substituting these identities into~\eqref{eq:metric_target} yields
\[
  T_\lambda=\sqrt{1+\lambda}\,M+N.
\]
Since $\operatorname{col}(N)\subseteq\operatorname{col}(M)$, the target already satisfies the rank constraint,
\[
  \operatorname{rank}(T_\lambda)\le\operatorname{rank}(M)\le R.
\]
Consequently, \eqref{eq:closed_form} gives
\[
  Z_\lambda=T_\lambda C_\lambda^{-1/2}=M+N.
\]
The new-task loss and historical drift both vanish,
\begin{align*}
  f(Z_\lambda)&=\tfrac12\|MP_n+NP_n-N\|_F^2=0,\\
  v_{P_o}(Z_\lambda-M)&=\|NP_o\|_F^2=0.
\end{align*}

For any $D$ satisfying $U_o^\top D=0$, the columns of $DP_n$ are orthogonal to those of $N$. Hence $\langle DP_n,N\rangle=0$, and
\begin{align*}
  2f(M+D)&=\|DP_n-N\|_F^2\\
          &=\|DP_n\|_F^2+\|N\|_F^2\\
          &\ge\|N\|_F^2>0.
\end{align*}
This proves~\eqref{eq:reuse_lower_bound} for any rank of $D$.
\end{proof}

\begin{corollary}[Safe reuse under isotropic residual protection]
  \label{cor:isotropic_reuse}
  Under the hypotheses of Theorem~\ref{thm:reuse} ($P_o P_n = 0$, $M = M P_o$, $N = N P_n$, $\operatorname{col}(N) \subseteq \operatorname{col}(M)$, $\operatorname{rank}(M) \le R$, $N \neq 0$), take
  \[
    f(Z) = \frac{1}{2}\|(Z - N) P_n\|_F^2, \qquad L = 1, \qquad
    \bar{\Sigma} = P_o + \delta I, \quad \delta \ge 0, \quad 0 \le \lambda < \infty.
  \]
  Then the exact global surrogate minimizer of RSR is
  \begin{equation}
    Z_\lambda = M + \frac{N}{1 + \lambda \delta},
    \label{eq:isotropic_solution}
  \end{equation}
  which satisfies $\operatorname{rank}(Z_\lambda) \le R$, $v_{P_o}(Z_\lambda - M) = 0$, $v_{\bar{\Sigma}}(Z_\lambda - M) = \frac{\delta \|N\|_F^2}{(1+\lambda\delta)^2}$, and the strict new-task loss advantage
  \begin{equation}
    f(Z_\lambda) = \frac{1}{2}\!\left(\frac{\lambda \delta}{1 + \lambda \delta}\right)^2 \|N\|_F^2
    < \frac{1}{2}\|N\|_F^2 \le f(M + D_c), \qquad \forall\, D_c \text{ with } U_o^\top D_c = 0.
    \label{eq:isotropic_advantage}
  \end{equation}
\end{corollary}

\begin{proof}
As in Theorem~\ref{thm:reuse}, $G=-N$. Write $a=1+\lambda\delta>0$. The metric decomposes as
\[
  C_\lambda=aI+\lambda P_o=(a+\lambda)P_o+a(I-P_o).
\]
Using $M=MP_o$ and $NP_o=0$ gives
\begin{align*}
  T_\lambda
  &=MC_\lambda^{1/2}-GC_\lambda^{-1/2}\\
  &=\sqrt{a+\lambda}\,M+a^{-1/2}N.
\end{align*}
The inclusion $\operatorname{col}(N)\subseteq\operatorname{col}(M)$ implies $\operatorname{rank}(T_\lambda)\le R$. Thus no truncation is necessary, and
\[
  Z_\lambda=T_\lambda C_\lambda^{-1/2}=M+a^{-1}N.
\]
For $D_\lambda=Z_\lambda-M$, the two drift measures are
\begin{align*}
  v_{P_o}(D_\lambda)&=a^{-2}\|NP_o\|_F^2=0,\\
  v_{\bar{\Sigma}}(D_\lambda)
  &=v_{P_o}(D_\lambda)+\delta\|D_\lambda\|_F^2
    =\frac{\delta\|N\|_F^2}{(1+\lambda\delta)^2}.
\end{align*}
Since $MP_n=0$ and $NP_n=N$, substitution into the new-task loss yields
\begin{align*}
  f(Z_\lambda)
  &=\tfrac12\|(a^{-1}-1)N\|_F^2\\
  &=\frac12\left(\frac{\lambda\delta}{1+\lambda\delta}\right)^2\|N\|_F^2.
\end{align*}
For finite $\lambda\delta$, the fraction is strictly below one. Since $N\ne0$, applying~\eqref{eq:reuse_lower_bound} to any $D_c$ with $U_o^\top D_c=0$ gives
\[
  f(Z_\lambda)<\tfrac12\|N\|_F^2\le f(M+D_c). \qedhere
\]
\end{proof}

\textit{Scope note.} Corollary~\ref{cor:isotropic_reuse} is a structured special case ($F F^\top = P_o$) illustrating how an isotropic residual $\delta I$ attenuates plasticity by $(1+\lambda\delta)^{-1}$ without eliminating reuse ($\delta = 0$ recovers Theorem~\ref{thm:reuse}, while the advantage vanishes as $\lambda\delta \to \infty$).

\subsection{Drift Monotonicity and Attained-Budget Optimality}
Let $D_\lambda = Z_\lambda - M$. We first state and prove the drift-monotonicity and budget-optimality properties of exact RSR updates.

\begin{proposition}[Drift monotonicity and attained-budget optimality]
  \label{prop:budget}
  For fixed $(M, G, L, R, \bar{\Sigma})$ and any exact global minimizer $Z_\lambda$, $v(D_\lambda)$ is nonincreasing in $\lambda$. If $\operatorname{rank}(M) \le R$ and $\lambda > 0$,
  \begin{equation}
    v(D_\lambda) \le \frac{\|G\|_F^2}{\lambda L}.
    \label{eq:drift_upper_bound}
  \end{equation}
  Moreover, $D_\lambda$ minimizes $q(D)$ over all $D$ satisfying $\operatorname{rank}(M+D) \le R$ and $v(D) \le v(D_\lambda)$.
\end{proposition}

\begin{proof}
\emph{Monotonicity.} Fix $0\le\lambda_1<\lambda_2$ and write $D_i=Z_{\lambda_i}-M$ for $i=1,2$. Comparing each minimizer with the other gives
\begin{align*}
  q(D_1)+\frac{\lambda_1}{2}v(D_1)
  &\le q(D_2)+\frac{\lambda_1}{2}v(D_2),\\
  q(D_2)+\frac{\lambda_2}{2}v(D_2)
  &\le q(D_1)+\frac{\lambda_2}{2}v(D_1).
\end{align*}
Adding the inequalities eliminates both quadratic terms,
\[
  (\lambda_2-\lambda_1)\bigl[v(D_2)-v(D_1)\bigr]\le0.
\]
Since $\lambda_2>\lambda_1$, it follows that $v(D_2)\le v(D_1)$.

\emph{Drift bound.} If $\operatorname{rank}(M)\le R$, the zero update is feasible. Comparing with it yields
\[
  q(D_\lambda)+\frac{\lambda}{2}v(D_\lambda)\le0.
\]
Completing the square gives the uniform lower bound
\[
  q(D)=\frac L2\left\|D+\frac GL\right\|_F^2
       -\frac{\|G\|_F^2}{2L}\ge-\frac{\|G\|_F^2}{2L}.
\]
Combining the two inequalities for $\lambda>0$ gives~\eqref{eq:drift_upper_bound},
\[
  v(D_\lambda)\le-\frac{2q(D_\lambda)}{\lambda}
  \le\frac{\|G\|_F^2}{\lambda L}.
\]

\emph{Optimality at the attained budget.} For every feasible $D$ with $v(D)\le v(D_\lambda)$, penalized optimality implies
\[
  q(D_\lambda)\le q(D)+\frac{\lambda}{2}\bigl[v(D)-v(D_\lambda)\bigr]\le q(D). \qedhere
\]
\end{proof}

\subsection{Exactness of the Structured Small-Core Solver}
\begin{proof}[Proof of solver equivalence]
For $M=BA$ and $G=UV^\top$, factor the spectral target as
\[
  K_f=[B,U],\qquad
  P_*=\begin{bmatrix}AC_\lambda^{1/2}\\ -(C_\lambda^{-1/2}V)^\top\end{bmatrix},
  \qquad T_\lambda=K_fP_*.
\]
In each branch we retain up to $R$ positive eigenvalues and their orthonormal eigenvectors. If the target has rank below $R$, all nonzero singular directions are retained.

\emph{Left-core branch.} The Gram matrix of the right factor is exactly the matrix in~\eqref{eq:core_matrix},
\[
  P_*P_*^\top=
  \begin{bmatrix}
    AC_\lambda A^\top & -AV\\
    -V^\top A^\top & V^\top C_\lambda^{-1}V
  \end{bmatrix}=K.
\]
A thin QR factorization $K_f=QH_q$ gives
\[
  T_\lambda T_\lambda^\top=Q(H_qKH_q^\top)Q^\top.
\]
Let $S_R$ contain the retained eigenvectors of $H_qKH_q^\top$. Then $B^+=QS_R$ spans the retained left singular subspace, so
\[
  [T_\lambda]_R=B^+(B^+)^\top T_\lambda.
\]
Multiplying on the right by $C_\lambda^{-1/2}$ recovers~\eqref{eq:left_recovery},
\begin{align*}
  A^+&=(B^+)^\top T_\lambda C_\lambda^{-1/2}\\
     &=(B^+)^\top BA-(B^+)^\top UV^\top C_\lambda^{-1}.
\end{align*}

\emph{Right-Gram branch.} When $q_c\ge d_i$, let $S_R$ and $\Lambda$ denote the retained eigenvectors and diagonal matrix of positive eigenvalues of
\[
  T_\lambda^\top T_\lambda=P_*^\top(K_f^\top K_f)P_*.
\]
Set
\[
  B^+=T_\lambda S_R\Lambda^{-1/2},
  \qquad A^+=\Lambda^{1/2}S_R^\top C_\lambda^{-1/2}.
\]
The eigenvalue equation implies
\[
  (B^+)^\top B^+=\Lambda^{-1/2}S_R^\top T_\lambda^\top T_\lambda S_R\Lambda^{-1/2}=I.
\]
Projecting onto the retained right singular subspace gives the same form of the solution as in~\eqref{eq:closed_form},
\[
  B^+A^+=T_\lambda S_RS_R^\top C_\lambda^{-1/2}
         =[T_\lambda]_R C_\lambda^{-1/2}. \qedhere
\]
\end{proof}


\subsection{Proof of Theorem~\ref{thm:risk}, RCSM Majorization and Statistical Concentration}
\begin{proof}[Proof of Theorem~\ref{thm:risk}]
\emph{Historical risk.} Let $z=(W_0+M)x$. By $\beta$-smoothness,
\[
  \ell(z+Dx,y)-\ell(z,y)
  \le\langle\nabla_z\ell(z,y),Dx\rangle+\frac{\beta}{2}\|Dx\|_2^2.
\]
The historical second moment and its majorant satisfy
\[
  \mathbb{E}\|Dx\|_2^2=\operatorname{tr}(D\Sigma D^\top)
  =v_\Sigma(D)\le v(D).
\]
Taking expectations and applying Cauchy--Schwarz and~\eqref{eq:slope_bound} yields
\begin{align*}
  \mathcal{R}(M+D)-\mathcal{R}(M)
  &\le \mathbb{E}\langle\nabla_z\ell(z,y),Dx\rangle
      +\frac{\beta}{2}v_\Sigma(D)\\
  &\le \sqrt{\mathbb{E}\|\nabla_z\ell(z,y)\|_2^2}\sqrt{v_\Sigma(D)}
      +\frac{\beta}{2}v_\Sigma(D)\\
  &\le \alpha\sqrt{v(D)}+\frac{\beta}{2}v(D).
\end{align*}

\emph{Cumulative drift.} With a common feature map and majorant, the map $D\mapsto\sqrt{v_\Sigma(D)}=\|D\Sigma^{1/2}\|_F$ is a seminorm. Its triangle inequality gives
\begin{align*}
  \sqrt{v_\Sigma\!\left(\sum_{j=1}^J D_j\right)}
  &=\left\|\sum_{j=1}^J D_j\Sigma^{1/2}\right\|_F\\
  &\le\sum_{j=1}^J\sqrt{v_\Sigma(D_j)}
   \le\sum_{j=1}^J\sqrt{\epsilon_j}.
\end{align*}
Squaring both sides proves~\eqref{eq:cumulative_drift}.
\end{proof}

\begin{proof}[Proof of the RCSM empirical majorization in~\eqref{eq:rcsm_majorant}]
For feature blocks $X_j$ with $p_j$ rows, define
\[
  C_j=X_j^\top X_j,\qquad N_t=\sum_{j=1}^t p_j>0,\qquad
  \hat{\Sigma}_t=\frac{1}{N_t}\sum_{j=1}^t C_j.
\]
We prove $\bar{\Sigma}_t=H_t\succeq\hat{\Sigma}_t$ by induction in exact arithmetic.

\emph{Recursive mixture.} Initialize $N_0=0$ and $H_0=0$, so that $S_1=C_1/N_1=\hat{\Sigma}_1$.
For $t>1$, assume $H_{t-1}\succeq\hat{\Sigma}_{t-1}$. The recursive mixture and empirical second moment satisfy
\begin{align*}
  S_t&=\frac{N_{t-1}H_{t-1}+C_t}{N_t},\\
  \hat{\Sigma}_t&=\frac{N_{t-1}\hat{\Sigma}_{t-1}+C_t}{N_t}.
\end{align*}
Subtracting gives
\[
  S_t-\hat{\Sigma}_t
  =\frac{N_{t-1}}{N_t}(H_{t-1}-\hat{\Sigma}_{t-1})\succeq0.
\]

\emph{Spectral compression.} For every $t\ge1$, write
\[
  S_t=P_t\operatorname{diag}(v_t)P_t^\top,
  \qquad v_{t,1}\ge\cdots\ge v_{t,n}\ge0.
\]
Let $u=\min(s,n)$ and set $h_t=v_{t,u+1}$ if $u<n$, or $h_t=0$ otherwise. RCSM constructs
\[
  F_t=P_{t,1:u}\operatorname{diag}\!\left(\sqrt{(v_{t,1:u}-h_t)_+}\right),
  \qquad H_t=F_tF_t^\top+h_tI.
\]
In the basis $P_t$, the difference $H_t-S_t$ is diagonal with entries
\[
  \bigl[P_t^\top(H_t-S_t)P_t\bigr]_{ii}
  =\begin{cases}
    0, & i\le u,\\
    h_t-v_{t,i}\ge0, & i>u.
  \end{cases}
\]
Thus the compression preserves the required order at the base case and at every subsequent step,
\[
  \bar{\Sigma}_t=H_t\succeq S_t\succeq\hat{\Sigma}_t.
\]
For any update $D$, including one chosen adaptively, taking the trace after congruence by $D$ yields
\[
  v_{\bar{\Sigma}_t}(D)-v_{\hat{\Sigma}_t}(D)
  =\operatorname{tr}\!\left(D(\bar{\Sigma}_t-\hat{\Sigma}_t)D^\top\right)\ge0. \qedhere
\]
\end{proof}

\textbf{Finite-precision residual.} Let $\widetilde S_t$ denote the reconstruction from the clipped spectrum and let $\rho_t$ bound its residual,
\[
  \widetilde S_t=P_t\operatorname{diag}(v_t^+)P_t^\top,
  \qquad \rho_t\ge\|S_t-\widetilde S_t\|_2.
\]
For an exactly orthonormal eigenbasis, the unpadded compression majorizes $\widetilde S_t$. Adding $\rho_t I$ therefore gives
\[
  F_tF_t^\top+(h_t+\rho_t)I
  \succeq\widetilde S_t+\rho_t I\succeq S_t.
\]
In finite precision, we bound the spectral residual by the Frobenius residual plus a safety margin and verify the minimum eigenvalue of the reconstruction difference (Appendix~\ref{app:rcsm_impl}).

\textbf{Accumulation of compression error.} Define $E_t=H_t-\hat{\Sigma}_t$ and $K_t=H_t-S_t\succeq0$. Since $S_1=\hat{\Sigma}_1$, we have $E_1=K_1$. For $t>1$,
\begin{align*}
  E_t&=(H_t-S_t)+(S_t-\hat{\Sigma}_t)\\
     &=K_t+\frac{N_{t-1}}{N_t}E_{t-1}.
\end{align*}
Multiplying by $N_t$ and summing the recursion gives
\[
  E_t=\frac{1}{N_t}\sum_{j=1}^t N_jK_j\succeq0.
\]
Thus each update carries forward the compression errors of earlier majorants.

\textbf{Statistical concentration.} Suppose $x_1,\ldots,x_n$ are i.i.d.\ historical features with $\|x_i\|_2\le K_x$ under a fixed or independently chosen feature map. For $0<\zeta<1$, the two-sided matrix Bernstein inequality \citep{tropp2012user} gives, with probability at least $1-\zeta$,
\begin{equation}
  \|\hat{\Sigma} - \Sigma\|_2 \le \eta_n = K_x^2\!\left(\sqrt{\tfrac{2\log(2d_i/\zeta)}{n}} + \tfrac{2\log(2d_i/\zeta)}{3n}\right).
  \label{eq:bernstein}
\end{equation}
\begin{proof}[Proof of~\eqref{eq:bernstein}]
Define the independent, centered, self-adjoint matrices
\[
  Y_i=x_ix_i^\top-\Sigma,\qquad
  \hat{\Sigma}-\Sigma=\frac1n\sum_{i=1}^n Y_i.
\]
Both $x_ix_i^\top$ and $\Sigma$ lie between $0$ and $K_x^2 I$ in the positive semidefinite order. Consequently,
\[
  -K_x^2 I\preceq Y_i\preceq K_x^2 I,\qquad
  \|Y_i\|_2\le K_x^2,\qquad
  \left\|\sum_{i=1}^n\mathbb{E}[Y_i^2]\right\|_2\le nK_x^4.
\]
Applying matrix Bernstein to $\sum_i Y_i$ with $u=\log(2d_i/\zeta)$ yields
\[
  \Pr\!\left\{\left\|\sum_{i=1}^n Y_i\right\|_2
  > K_x^2\left(\sqrt{2nu}+\frac{2u}{3}\right)\right\}
  \le 2d_i e^{-u}=\zeta.
\]
Dividing the threshold by $n$ gives~\eqref{eq:bernstein}.
\end{proof}

On this event, an empirical majorant $\bar{\Sigma}\succeq\hat{\Sigma}$ yields a population majorant after isotropic padding,
\[
  \Sigma\preceq\hat{\Sigma}+\eta_n I\preceq\bar{\Sigma}+\eta_n I.
\]
The experiments use the empirical RCSM majorant without this padding. Heterogeneous independent tasks require separate concentration terms for each task and a shared fixed feature map.

\subsection{Within-Task Descent, Cross-Layer Rank Allocation and Batch-Transaction Corollary}

\begin{proposition}[Monotone descent within a fixed task]
  \label{prop:descent}
  Suppose $f$ is $L_f$-smooth and bounded below by $f_{\inf}$. With exact gradients, a fixed rank cap containing $M_0$, and $L > L_f$, exact RSR updates satisfy
  \begin{align}
    f(M_{j+1}) &\le f(M_j) - \frac{L - L_f}{2}\|D_j\|_F^2 - \frac{\lambda}{2} v(D_j), \label{eq:monotone_descent}\\
    &\min_{0 \le j < J} \|D_j\|_F^2 \le \frac{2(f(M_0) - f_{\inf})}{J(L - L_f)}. \label{eq:step_rate}
  \end{align}
  Every convergent subsequence converges to a rank-constrained spectral-projection fixed point.
\end{proposition}

\begin{proof}
\emph{One-step descent.} Write $D_j=M_{j+1}-M_j$. Since $M_j$ is feasible, comparison with the zero update gives
\[
  \langle\nabla f(M_j),D_j\rangle+\frac L2\|D_j\|_F^2
  +\frac{\lambda}{2}v(D_j)\le0.
\]
Combining this with $L_f$-smoothness yields~\eqref{eq:monotone_descent},
\begin{align*}
  f(M_{j+1})-f(M_j)
  &\le\langle\nabla f(M_j),D_j\rangle+\frac{L_f}{2}\|D_j\|_F^2\\
  &\le-\frac{L-L_f}{2}\|D_j\|_F^2-\frac{\lambda}{2}v(D_j).
\end{align*}

\emph{Step bound.} Summing over $j=0,\ldots,J-1$ and using $v(D_j)\ge0$ gives
\[
  \frac{L-L_f}{2}\sum_{j=0}^{J-1}\|D_j\|_F^2
  \le f(M_0)-f(M_J)\le f(M_0)-f_{\inf}.
\]
Since $L>L_f$, the minimum squared step satisfies
\[
  \min_{0\le j<J}\|D_j\|_F^2
  \le\frac1J\sum_{j=0}^{J-1}\|D_j\|_F^2
  \le\frac{2[f(M_0)-f_{\inf}]}{J(L-L_f)}.
\]

\emph{Limit points.} The sum of squared steps is finite, so $D_j\to0$. Along any convergent subsequence,
\[
  M_{j_k}\to M_\star,\qquad M_{j_k+1}=M_{j_k}+D_{j_k}\to M_\star.
\]
The rank constraint is closed, so $M_\star$ is feasible. Write $\Phi_{\lambda,M}$ for~\eqref{eq:penalized_surrogate} evaluated at base point $M$ with $G=\nabla f(M)$. For any feasible $Z$, optimality gives
\[
  \Phi_{\lambda,M_{j_k}}(M_{j_k+1})\le\Phi_{\lambda,M_{j_k}}(Z).
\]
Continuity of $\nabla f$ lets us pass to the limit, proving the fixed-point condition
\[
  \Phi_{\lambda,M_\star}(M_\star)\le\Phi_{\lambda,M_\star}(Z)
  \qquad \text{for every }Z\text{ with }\operatorname{rank}(Z)\le R. \qedhere
\]
\end{proof}

\textbf{Cross-layer rank allocation (theoretical extension).} Across layers $\ell = 1,\dots,m$ with a separable majorizer and squared whitened singular values $\theta_{\ell j} = \sigma_j^2(T_{\lambda,\ell})$, choosing layer ranks $k_\ell$ alters the optimal total surrogate by
\begin{equation}
  \text{constant} - \frac{1}{2}\sum_{\ell=1}^m \sum_{j \le k_\ell} \theta_{\ell j}.
  \label{eq:global_rank}
\end{equation}
With uniform per-rank costs, selecting the largest $\theta_{\ell j}$ across layers maximizes the retained energy. For heterogeneous integer costs and total budget $P$, define the cost of one rank and the value of the first $k$ directions by
\[
  c_\ell=d_{o,\ell}+d_{i,\ell},\qquad
  V_\ell(k)=\frac12\sum_{j=1}^k\theta_{\ell j}.
\]
Let $F_\ell(p)$ be the largest retained value for the first $\ell$ layers with budget $p$. Conditioning on the rank assigned to layer $\ell$ gives the recurrence
\[
  F_0(p)=0,\qquad
  F_\ell(p)=\max_{\substack{0\le k\le R_\ell\\c_\ell k\le p}}
  \bigl\{F_{\ell-1}(p-c_\ell k)+V_\ell(k)\bigr\}.
\]
The optimum $F_m(P)$ can be computed in $O(mP R_{\max})$ time using $O(P)$ rolling memory.

\begin{corollary}[Accepted minibatch transaction under numerical tolerances]
  \label{cor:batch_transaction}
  Fix the current minibatch, frozen teacher snapshot, random state, and classifier head. Let $f_{\mathrm{base}}$ and $f_{\mathrm{trial}}$ denote the joint base and trial losses, and let $D_\ell$ denote the actual stored-precision candidate update at adapted layer $\ell$. Suppose every adapted layer passes the post-writeback proxy guard
  \[
    \Phi_{\lambda,\ell}(Z_\ell) = q_\ell(D_\ell) + \frac{\lambda}{2} v_\ell(D_\ell) \le \tau_\ell,
  \]
  and the joint trial forward pass satisfies the same-batch majorizer check~\eqref{eq:backtrack_check}:
  \[
    f_{\mathrm{trial}} - f_{\mathrm{base}} - \sum_\ell q_\ell(D_\ell) \le e_f,
    \qquad e_f = \epsilon_{\mathrm{loss}} + \epsilon_{\mathrm{rel}} \max(1, |f_{\mathrm{base}}|, |f_{\mathrm{trial}}|).
  \]
  Then the accepted joint adapter transaction satisfies
  \begin{equation}
    f_{\mathrm{trial}} \le f_{\mathrm{base}} - \frac{\lambda}{2}\sum_\ell v_\ell(D_\ell) + \sum_\ell \tau_\ell + e_f.
    \label{eq:batch_transaction_bound}
  \end{equation}
\end{corollary}

\begin{proof}
Rearranging the proxy guard for layer $\ell$ gives
\[
  q_\ell(D_\ell)\le\tau_\ell-\frac{\lambda}{2}v_\ell(D_\ell).
\]
Substituting these bounds into the joint majorization check~\eqref{eq:backtrack_check} yields
\begin{align*}
  f_{\mathrm{trial}}-f_{\mathrm{base}}
  &\le\sum_\ell q_\ell(D_\ell)+e_f\\
  &\le-\frac{\lambda}{2}\sum_\ell v_\ell(D_\ell)+\sum_\ell\tau_\ell+e_f.
\end{align*}
Adding $f_{\mathrm{base}}$ to both sides gives~\eqref{eq:batch_transaction_bound}.
\end{proof}

\textbf{Interpretation and limits.} For a layer that retains its previous adapter, $D_\ell=0$ implies $q_\ell(D_\ell)=v_\ell(D_\ell)=\Phi_{\lambda,\ell}(Z_\ell)=0$. Its tolerance contribution can therefore be set to zero. The accepted transaction strictly decreases the loss on the current minibatch whenever
\[
  \frac{\lambda}{2}\sum_\ell v_\ell(D_\ell)>\sum_\ell\tau_\ell+e_f.
\]
Otherwise, the numerical tolerances bound any increase in the loss. 

\subsection{Uniform Guarantees under Task-Boundary Anchoring}
\label{app:task_anchor}

Equation~\eqref{eq:penalized_surrogate} penalizes each update relative to the current adapter. We study a variant that keeps the loss approximation centered at the current iterate but measures drift from the adapter $M_a$ at the start of task $t$. This distinction matters because small updates in the same direction can accumulate over a long task.

\begin{theorem}[Uniform Task-Level Historical Drift Control]
  \label{thm:anchor_drift}
  Let $\mathcal{M}_R=\{Z:\operatorname{rank}(Z)\le R\}$ and $M_0=M_a\in\mathcal{M}_R$. Fix $\lambda>0$, a historical second-moment majorant $\bar{\Sigma}\succeq\Sigma\succeq0$, and a differentiable task objective $f$ with $f_{\inf}=\inf_{Z\in\mathcal{M}_R}f(Z)>-\infty$. Write $v=v_{\bar{\Sigma}}$ and $\Delta_f=f(M_a)-f_{\inf}$. Consider the modified objective
  \[
    F_\lambda(M)=f(M)+\frac{\lambda}{2}v(M-M_a).
  \]
  At step $j$, let $G_j=\nabla f(M_j)$ and $q_j(D)=\langle G_j,D\rangle+\frac{L_j}{2}\|D\|_F^2$ for $L_j>0$. Replace the penalty $v(Z-M_j)$ in~\eqref{eq:penalized_surrogate} by $v(Z-M_a)$ and choose
  \[
    M_{j+1}\in\arg\min_{Z\in\mathcal{M}_R}\Phi_{j,\lambda}^{a}(Z),
    \qquad
    \Phi_{j,\lambda}^{a}(Z)=q_j(Z-M_j)+\frac{\lambda}{2}v(Z-M_a).
  \]
  If each accepted step $D_j=M_{j+1}-M_j$ satisfies $f(M_{j+1})\le f(M_j)+q_j(D_j)$, then $F_\lambda(M_j)$ is nonincreasing and
  \[
    \sup_{J\ge0}v_\Sigma(M_J-M_a)
    \ \le\ \sup_{J\ge0}v(M_J-M_a)
    \ \le\ \frac{2\Delta_f}{\lambda}.
  \]
\end{theorem}

\begin{proof}
  We first compute the update. Set $E_j=M_j-M_a$, $D=Z-M_j$, and $C_j=L_jI+\lambda\bar{\Sigma}\succ0$. Expanding $v(E_j+D)$ gives
  \[
    \Phi_{j,\lambda}^{a}(Z)-\Phi_{j,\lambda}^{a}(M_j)
    =\langle \widetilde G_j,D\rangle+\frac12\operatorname{tr}(DC_jD^\top),
    \qquad
    \widetilde G_j=G_j+\lambda E_j\bar{\Sigma}.
  \]
  Completing the square as in~\eqref{eq:complete_square} yields
  \[
    \Phi_{j,\lambda}^{a}(Z)-\Phi_{j,\lambda}^{a}(M_j)
    =\frac12\|ZC_j^{1/2}-T_j\|_F^2-\frac12\|\widetilde G_j C_j^{-1/2}\|_F^2,
  \]
  where $T_j=M_jC_j^{1/2}-\widetilde G_j C_j^{-1/2}=(L_jM_j-G_j+\lambda M_a\bar{\Sigma})C_j^{-1/2}$. Since right multiplication by $C_j^{1/2}$ preserves rank, Theorem~\ref{thm:exact_replacement} gives the exact update $M_{j+1}=[T_j]_R C_j^{-1/2}$.

  Since $M_j$ is feasible, comparing the minimizer with $M_j$ gives
  \[
    q_j(D_j)+\frac{\lambda}{2}v(E_{j+1})
    \le \Phi_{j,\lambda}^{a}(M_j)=\frac{\lambda}{2}v(E_j).
  \]
  Combining this inequality with the accepted majorization condition gives
  \[
    F_\lambda(M_{j+1})-F_\lambda(M_j)
    \le q_j(D_j)+\frac{\lambda}{2}\bigl[v(E_{j+1})-v(E_j)\bigr]\le0.
  \]
  Thus $F_\lambda(M_J)\le F_\lambda(M_a)=f(M_a)$ for every $J\ge0$. Rearranging and using $\Sigma\preceq\bar{\Sigma}$ yields
  \[
    v_\Sigma(E_J)\le v(E_J)\le\frac{2[f(M_a)-f(M_J)]}{\lambda}
    \le\frac{2\Delta_f}{\lambda}.
  \]
  Taking the supremum over $J$ proves the claim.
\end{proof}

\begin{theorem}[Uniform Historical-Risk Bound]
  \label{thm:anchor_risk}
  Under the assumptions of Theorem~\ref{thm:anchor_drift}, consider the anchored objective $F_\lambda(M)=f(M)+\frac{\lambda}{2}v(M-M_a)$ and its iterates. Let $\mathcal{R}(M)=\mathbb{E}[\ell((W_0+M)x,y)]$ be the historical risk for a fixed distribution of $(x,y)$ with $\mathbb{E}[xx^\top]=\Sigma$. Suppose $\mathcal{R}(M_a)$ is finite, $\ell$ is $\beta$-smooth in its first argument, and the slope bound~\eqref{eq:slope_bound} holds at $M_a$. Then
  \[
    \sup_{J\ge0}\bigl[\mathcal{R}(M_J)-\mathcal{R}(M_a)\bigr]
    \le \alpha\sqrt{\frac{2\Delta_f}{\lambda}}+\frac{\beta\Delta_f}{\lambda}.
  \]
\end{theorem}

\begin{proof}
  Fix $J$ and set $E_J=M_J-M_a$ and $z_a=(W_0+M_a)x$. Applying smoothness at the same historical reference $z_a$ for every $J$ and then Cauchy--Schwarz gives
  \begin{align*}
    \mathcal{R}(M_J)-\mathcal{R}(M_a)
    &\le \mathbb{E}\langle\nabla_z\ell(z_a,y),E_Jx\rangle
        +\frac{\beta}{2}\mathbb{E}\|E_Jx\|_2^2\\
    &\le \alpha\sqrt{v_\Sigma(E_J)}+\frac{\beta}{2}v_\Sigma(E_J)
     \le \alpha\sqrt{\frac{2\Delta_f}{\lambda}}+\frac{\beta\Delta_f}{\lambda}.
  \end{align*}
  The last inequality follows from Theorem~\ref{thm:anchor_drift}. The right-hand side is independent of $J$, so the same bound holds for the supremum.
\end{proof}

\textit{Scope.} With $\Sigma=\hat{\Sigma}_{t-1}$, RCSM supplies the empirical majorant in~\eqref{eq:rcsm_majorant} for the collected historical features. A population guarantee requires domination of the population second moment. Both theorems concern the anchored variant with one fixed objective and exact majorization throughout the task. 
\section{Experimental Details}
\label{app:details}

\subsection{Algebraically Exact Structured Solver and Complexity}
\label{app:acceleration}

\textbf{Gradient factors and conditional exact zero-row filtering.} Let $m = d_o$ and $n = d_i$. Flattening token activations across a minibatch of $B_{\mathrm{batch}}$ images yields $p_b = 197 B_{\mathrm{batch}}$ rows, producing output derivatives $J \in \mathbb{R}^{p_b \times m}$ with loss reduction already absorbed and inputs $X \in \mathbb{R}^{p_b \times n}$ such that $G = J^\top X$. Conditional fast zero-row probing is applied to 3D MLP FC1 output gradients of width $3072$ that contain at least two tokens and have no auxiliary parameters. If the second token contains any nonzero entry, execution proceeds directly along the native path. Otherwise, we retain the exact nonzero row index set $I = \{i : \exists j,\, J_{ij} \neq 0\}$ of cardinality $p' = |I|$, preserving the identity $G = J_I^\top X_I$ without any thresholding approximation. When $p' > n$, a reduced QR factorization $X_I^\top = Q_v H_v$ yields the compressed factors $U = J_I^\top H_v^\top$ and $V = Q_v$; when $p' \le n$, we bypass the input-side QR factorization and directly set $U = J_I^\top$ and $V = X_I^\top$. The resulting gradient factor width is $k = \min\{n, p'\}$, which need not equal the exact algebraic rank.

\textbf{Left-core, right-Gram and division-safe metric roots.} Let $K_f = [B, U] \in \mathbb{R}^{m \times w}$ with $w = r + k$ and $q_c = \min(m, w)$. Given $a = L + \lambda \delta$ and $C_\lambda = aI + \lambda F F^\top$, eigendecompose the $s \times s$ Gram matrix $F^\top F = P \operatorname{diag}(\mu) P^\top$, set $D_f = F P$ and $b_i = \sqrt{a + \lambda \mu_i}$, and apply the division-safe metric roots (valid even at $\mu_i = 0$):
\begin{equation}
  C_\lambda^{\pm 1/2} = a^{\pm 1/2} I + D_f \operatorname{diag}(c^\pm) D_f^\top, \qquad
  c_i^+ = \frac{\lambda}{b_i + \sqrt{a}}, \qquad
  c_i^- = -\frac{c_i^+}{\sqrt{a}\, b_i}.
  \label{eq:metric_root}
\end{equation}
Define $P_* = [A C_\lambda^{1/2};\, -(C_\lambda^{-1/2} V)^\top]$ so that $T_\lambda = K_f P_*$:
\begin{itemize}
  \item \emph{Left-core branch ($q_c < n$):} Compute thin QR $K_f = Q H_q$, form $Y = H_q P_*$, take the leading $R$ eigenvectors $S_R$ of $Y Y^\top$ (equivalently $H_q K H_q^\top$), set $B^+ = Q S_R$, and recover $A^+ = (B^+)^\top(M - G C_\lambda^{-1})$ via thin factors and Woodbury~\eqref{eq:woodbury}.
  \item \emph{Right-Gram branch ($q_c \ge n$):} Form the $n \times n$ Gram matrix $P_*^\top (K_f^\top K_f) P_*$ blockwise from $B^\top B, B^\top U, U^\top U$. Using its leading positive eigenvalues $\Lambda$ and eigenvectors $S_R$ (with near-zero spectrum protection in Appendix~\ref{app:mixed_precision}), recover $B^+ = K_f P_* S_R \Lambda^{-1/2}$ and $A^+ = \Lambda^{1/2} S_R^\top C_\lambda^{-1/2}$.
\end{itemize}
Both branches perform full symmetric eigendecomposition followed by rank-$R$ truncation with no randomized spectral approximation and no cross-batch candidate reuse.

\textbf{Complexity.} Table~\ref{tab:app_complexity} summarizes the asymptotic costs for $w \le m$. Crucially, the order of the eigendecomposition is $\min\{q_c, n\} = \min\{m, r+k, n\}$ rather than a fixed $R$. Specifically, for $n = 768$ and $r \le 16$, the core dimension is at most $80$ when $k = 64$, $272$ when $k = 256$ and up to $768$ when $k = 768$, at which point the thin factors approach dense scale.

\begin{table}[ht]
  \caption{Asymptotic time and workspace complexity of the structured solver.}
  \label{tab:app_complexity}
  \vskip 0.08in
  \begin{center}
  \begin{small}
  \begin{tabular}{ll}
    \toprule
    Component & Asymptotic Complexity \\
    \midrule
    Dense target + SVD (reference) & Space $O(mn)$; Time $O(mn\min(m, n))$ \\
    Metric small eigendecomposition ($F^\top F$) & $O(ns^2 + s^3)$ \\
    Metric-root application ($C_\lambda^{\pm 1/2}$) & $O(wns)$ \\
    Left-core QR, assembly, and Eigh ($q_c < n$) & $O(mw^2 + q_c w n + q_c^2 n + q_c^3)$; Eigh workspace $O(q_c^2)$ \\
    Right-Gram assembly and Eigh ($q_c \ge n$) & $O(mw^2 + w^2 n + w n^2 + n^3)$; Eigh workspace $O(n^2)$ \\
    \bottomrule
  \end{tabular}
  \end{small}
  \end{center}
\end{table}

\subsection{Recursive Covariance Spectral Majorant Construction}
\label{app:rcsm_impl}

\textbf{Exact recursive construction.} RCSM accumulates the current-task uncentered second moment in one pass and recursively mixes it with the previous PSD majorant. For a layer of input width $n = d_i$, let $X_t \in \mathbb{R}^{p_t \times n}$ collect the features scanned at the end of task $t$, with cumulative count $N_t = \sum_{j=1}^t p_j$, current-task accumulation $C_t = X_t^\top X_t$ and empirical uncentered second moment $\hat{\Sigma}_t = \frac{1}{N_t}\sum_{j=1}^t X_j^\top X_j$. Given the previous majorant $H_{t-1} = \bar{\Sigma}_{t-1} = F_{t-1}F_{t-1}^\top + \delta_{t-1}I$ ($N_0 = 0, H_0 = 0$), we form the recursively mixed second moment and its descending eigendecomposition:
\begin{equation}
  S_t = \operatorname{sym}\!\left(\frac{N_{t-1}H_{t-1} + C_t}{N_t}\right) = P_t \operatorname{diag}(v_t) P_t^\top.
  \label{eq:rcsm_mix}
\end{equation}
Setting $u = \min(s, n)$, non-negative clipped spectrum $v_t^+$ and tail pivot $h_t = v^+_{t, u+1}$ ($h_t = 0$ if $u = n$), we compress the leading directions and upper-bound the discarded tail by an isotropic residual:
\begin{equation}
  F_t = P_{t, 1:u}\operatorname{diag}\!\Big(\sqrt{(v^+_{t, 1:u} - h_t)_+}\Big),\qquad
  \delta_t = h_t + \rho_t,
  \label{eq:rcsm_update}
\end{equation}
yielding $\bar{\Sigma}_t = F_t F_t^\top + \delta_t I$, where $\rho_t = 0$ in exact arithmetic. By induction, RCSM satisfies the deterministic empirical majorization
\begin{equation}
  \bar{\Sigma}_t \succeq S_t \succeq \hat{\Sigma}_t,
  \label{eq:rcsm_majorant}
\end{equation}
certifying $v_{\hat{\Sigma}_t}(D) \le v_{\bar{\Sigma}_t}(D)$ uniformly for every update $D$.

\textbf{Finite-precision scan and verification.} At the end of task $t$, we perform one deterministic pass over the current-task training set using test transforms, unshuffled ordering, sample-ID deduplication and all $197$ tokens per image. On device, $C_t = \sum_b X_b^\top X_b$ is accumulated in FP64 over $p_t$ feature rows and mixed via~\eqref{eq:rcsm_mix} in FP64. Let $\epsilon_{64}$ be FP64 machine epsilon. If $\min_i v_{t,i} < -64 \epsilon_{64} n \max(\|S_t\|_F, \mathrm{tiny})$, an error is raised; otherwise negative eigenvalues are clipped to $v_t^+$ and the finite-precision isotropic padding $\rho_t$ in~\eqref{eq:rcsm_update} absorbs the reconstruction residual plus a floating-point safety margin:
\begin{equation}
  \delta_t = h_t + \|S_t - P_t \operatorname{diag}(v_t^+) P_t^\top\|_F + 32 \epsilon_{64} n \max(\|S_t\|_F, \mathrm{tiny}).
  \label{eq:rcsm_numeric_delta}
\end{equation}
The implementation verifies the minimum eigenvalue of the reconstruction difference before releasing $C_t$, updating $N_t \leftarrow N_{t-1} + p_t$ and freezing the exported metric for task $t+1$. 

\subsection{Mixed-Precision Solver, Numerical Validation and Fallbacks}
\label{app:mixed_precision}

\textbf{Mixed-precision computation.} To balance computational efficiency and numerical stability, we adopt a mixed-precision strategy for the structured spectral solver. All main experiments employ factorized core construction and thin QR decomposition without cross-minibatch candidate reuse. Automatic mixed precision is disabled and matrix multiplications are performed at the highest available precision for the specified data type. Specifically, we perform gradient factorization, metric-root computation, eigendecomposition of $F^\top F$, core or Gram matrix construction, spectral decomposition and low-rank factor recovery in FP32. For the left-core branch, we improve the numerical stability of the Woodbury computation by constructing $I + \frac{\lambda}{a}F^\top F$ and its Cholesky factor directly from the original FP64 covariance sketch. The intermediate product $F^\top V$ is computed in FP32 and promoted to FP64 for the triangular solve, after which the result is converted back to FP32. The right-Gram branch bypasses this computation. Historical covariance accumulation, projected-energy consistency checks and post-writeback evaluations of functional drift and surrogate objectives are performed in FP64. An FP64 fallback solver is additionally employed when the structured solver fails numerical validation.

\textbf{Normalized shifted eigensolve and thresholds.} For the main core matrix $K_c$ of order $d$, we symmetrize $S_c = (K_c + K_c^\top)/2$, normalize $M_c = S_c / c$ with $c = \max(\|S_c\|_\infty, 10^{-12})$, compute $\operatorname{eigh}(M_c + \xi I)$ with shift $\xi = 0.001$, subtract $\xi$ to obtain spectrum $v$ and eigenvectors $P$, validate Table~\ref{tab:app_thresholds} and rescale by $c$.

\begin{table}[ht]
  \caption{Numerical validation thresholds for the structured FP32 eigensolve and FP64 projected-energy check.}
  \label{tab:app_thresholds}
  \vskip 0.08in
  \begin{center}
  \begin{small}
  \begin{tabular}{ll}
    \toprule
    Check & Acceptance Criterion \\
    \midrule
    Full-spectrum relative residual & $\|M_c P - P \operatorname{diag}(v)\|_F / \max(\|M_c\|_F, \mathrm{tiny}) \le \max(10^{-5}, 6\epsilon_{32}\sqrt{d})$ \\
    Eigenvector orthogonality & $\|P^\top P - I\|_F / \sqrt{d} \le 5 \times 10^{-6}$ \\
    Top-$R$ relative residual & Normalized by retained spectrum $\ell_2$ norm (tiny-guarded) $\le 10^{-5}$ \\
    Finiteness and ordering & Non-finite or out-of-order eigenvalues trigger exception \\
    PSD negative-spectrum guard & No eigenvalue below $-64 \epsilon \max(\max_i |v_i|, \mathrm{tiny})$ \\
    Right-Gram inverse square root & Minimum retained eigenvalue must exceed $64 \epsilon \max(v_{\max}, \mathrm{tiny})$ \\
    FP64 projected-energy consistency & Relative discrepancy vs.\ main retained spectral energy $\le 10^{-5}$ \\
    \bottomrule
  \end{tabular}
  \end{small}
  \end{center}
\end{table}

\textbf{FP64 projected-energy consistency check.} Letting $T = M - G C_\lambda^{-1}$, we compute an FP64 thin QR basis $Q'$ of the candidate $B'$, form $P_0 = {Q'}^\top T$ via thin factors, and evaluate the projected whitened energy $E = a\|P_0\|_F^2 + \lambda\|P_0 F\|_F^2 = \|{Q'}^\top T_\lambda\|_F^2$. If the relative discrepancy against the retained energy from the main eigensolver exceeds $10^{-5}$, the candidate is rejected. This check verifies numerical consistency between the FP32 eigensolve and the FP64 subspace energy, yielding the subspace reference value $\Phi_{\mathrm{ref}} = \frac{1}{2}\|T_\lambda\|_F^2 - \frac{1}{2}\|G C_\lambda^{-1/2}\|_F^2 - \frac{1}{2}E$, rather than serving as an independent formal certificate of global optimality.

\textbf{Separated fallback and post-writeback proxy guard.} Two distinct recovery mechanisms operate:
\begin{enumerate}
  \item \emph{Structured solver fallback:} To enhance numerical robustness, we employ a hierarchical fallback strategy whenever the structured eigensolver fails numerical validation or the candidate solution fails the optimality checks. Specifically, we sequentially attempt device-side eigendecomposition, CPU-based eigendecomposition in FP64, and thin singular value decomposition (SVD), terminating once a numerically valid solution is obtained. This strategy mitigates numerical instability in reduced-precision spectral computations while preserving the underlying optimization formulation.
  \item \emph{Post-writeback proxy guard:} After converting the candidate factors to the actual stored buffer precision, we evaluate $v(D) = \|H_D A_D F\|_F^2 + \delta \|H_D A_D\|_F^2$ via the thin QR factorization $[B', B] = Q_D H_D$, where $A_D = [A'; -A]$, to avoid catastrophic cancellation and verify that $\Phi_\lambda(Z) \le 10^{-6}\max\{1, |q(D)|\}$. If this condition is violated, non-native FP64 candidates are first recomputed once in forced FP64 from the original factors and rechecked at stored precision. If the violation persists, or if the candidate was already computed in native FP64, retaining the previous adapter $D = 0$, which yields $q = v = \Phi = 0$, is permitted \emph{only} when the previous factors are finite, the active rank is valid and the previous factors remain unchanged under stored precision. NaN or Inf values, invalid ranks, and unrecoverable errors are never masked by a zero update; instead, they raise an error.
\end{enumerate}

\subsection{Transactional Curvature Backtracking}
\label{app:transaction}

For all main experiments, we adopt a fixed initialization strategy for curvature backtracking. At the beginning of each minibatch, the curvature parameter is initialized to a prescribed value $L_0$. Whenever the majorization condition~\eqref{eq:backtrack_check} is violated, we geometrically increase the curvature according to $L \leftarrow gL$, with a growth factor of $g = 2$. We allow at most $15$ trials per minibatch and set the absolute and relative tolerances to $\epsilon_{\mathrm{loss}} = 10^{-7}$ and $\epsilon_{\mathrm{rel}} = 0$, respectively. The curvature is initialized independently for each minibatch to avoid dependence on previous backtracking trajectories.

\subsection{Classifier Alignment}
\label{app:head_ca}

\textbf{Cosine head and main training.} Each task appends a bias-free linear block initialized via \texttt{trunc\_normal\_} with standard deviation $0.02$, whereas linear-head ablations include a zero-initialized bias. Previous blocks remain frozen during main training and are unfrozen only during CA. Concatenating all seen blocks yields the cosine logits
\begin{equation}
  \ell_j(z) = 20\,\hat{w}_j^\top \hat{z}, \qquad \hat{x} = \frac{x}{\max\{\|x\|_2, 10^{-12}\}}.
  \label{eq:cosine_head}
\end{equation}
Main-head SGD uses an initial learning rate of $0.01$, momentum $0.9$, weight decay $5\times 10^{-4}$, and a template MultiStep decay schedule that scales the learning rate by $0.1$ at configured milestones. Because the training epoch counts for CUB-200 and ImageNet-R are smaller than the milestone at epoch $40$, no learning rate drop occurs during main training on these benchmarks. The adapter factors $B$ and $A$ are updated strictly by spectral replacement and never enter SGD.

\textbf{Paired semantic-shift compensation.} For $t > 0$, we extract paired representations $z_i^-$ and $z_i^+$ of the same training samples from task $t$ before and after adaptation, respectively. Both feature extraction procedures are performed in evaluation mode with identical deterministic preprocessing to ensure sample-wise correspondence. After estimating the statistics of newly introduced classes, we compensate for representation shifts by adjusting historical class means using a Gaussian kernel with bandwidth $\sigma = 4$, while keeping historical class covariances unchanged. For computational efficiency, historical prototypes are processed in groups of $32$. Specifically, the compensation is computed as follows:
\begin{equation}
  a_{ji} = \exp\!\left(-\frac{\|\mu_j - z_i^-\|_2^2}{2\sigma^2}\right) + 10^{-5}, \qquad
  \Delta\mu_j = \frac{\sum_i a_{ji}(z_i^+ - z_i^-)}{\sum_i a_{ji}}, \qquad
  \mu_j \leftarrow \mu_j + \Delta\mu_j.
  \label{eq:semantic_shift}
\end{equation}
The paired feature arrays are released immediately after shifting and are not stored in checkpoints.

\textbf{Gaussian prototype resampling and Classifier Alignment.} For each new class $j$ with $n_j$ training features under test transforms, empirical means and regularized covariances are computed as
\begin{equation}
  \mu_j = \frac{1}{n_j}\sum_{i=1}^{n_j} z_i, \qquad
  \Sigma_j = \frac{1}{n_j - 1}\sum_{i=1}^{n_j} (z_i - \mu_j)(z_i - \mu_j)^\top + 2\times 10^{-4} I.
  \label{eq:gauss_stats}
\end{equation}
In class-incremental learning (CIL), we require at least two training samples per class ($n_j \geq 2$) for covariance estimation. In domain-incremental learning (DIL), classes without observations are excluded, and the covariance normalization factor is set to $\max(n_j - 1, 1)$ to accommodate sparsely represented classes. To improve numerical stability on ImageNet-R, Cars-196, and the DIL benchmarks, we employ a higher-precision recovery procedure whenever Gaussian construction fails in FP32 despite finite inputs. Specifically, the covariance matrix is symmetrized in FP64, followed by Cholesky decomposition. When necessary, we introduce an adaptive diagonal regularization term $\delta_{\mathrm{CA}}I$, where
\begin{equation}
    \delta_{\mathrm{CA}}
    =
    \max(0,-\lambda_{\min})
    +
    \max\left(
        10^{-8},
        8\epsilon_{64}d
        \max_{i,j}|\Sigma_{ij}|
    \right).
\end{equation}
Here, $\lambda_{\min}$ denotes the smallest eigenvalue of the symmetrized covariance matrix, $\epsilon_{64}$ is the machine epsilon of FP64, and $d$ is the feature dimension. For $t > 0$, classifier alignment (CA) is performed for three epochs by jointly optimizing all classifier blocks while keeping the backbone and adapters frozen. At each epoch, we sample $256$ synthetic features per observed class from the corresponding Gaussian distribution, with class means scaled according to task recency:
\begin{equation}
  \tilde{z}_j \sim \mathcal{N}\!\left(\left[0.9 + 0.1\frac{\lfloor j/b \rfloor + 1}{t + 1}\right]\mu_j,\; \Sigma_j\right), \qquad
  \mathcal{L}_{\mathrm{CA}} = \mathrm{CE}\!\left(\frac{\ell(\tilde{z}_j)}{\tau \max(\|\ell(\tilde{z}_j)\|_2, 10^{-12})},\, j\right), \quad \tau = 0.1.
  \label{eq:ca_loss}
\end{equation}

\subsection{Complete Effective Hyperparameters and Reproducibility}
\label{app:hyperparams}

All CIL and DIL runs employ a frozen ViT-B/16-IN21K backbone with fused attention disabled and $24$ adapted layers consisting of QKV projections with $d_o = 2304$ and MLP FC1 layers with $d_o = 3072$, both sharing input dimension $d_i = 768$ across all $12$ blocks. We fix the adapter scale to $\gamma = 1$, random seed to 1993, batch size to $64$ with $16$ data-loading workers, $s = 32$, a fixed $\lambda$, the fixed-init curvature policy and the FP32 factorized thin-QR solver without candidate reuse or AMP. Training uses a head learning rate of $0.01$, the template MultiStep schedule, and $3$ CA epochs. Table~\ref{tab:app_hyperparams} lists all per-setting hyperparameters.

\begin{table}[ht]
  \caption{Complete effective hyperparameters for all reported runs, seed$=$1993.}
  \label{tab:app_hyperparams}
  \begin{center}
  \begin{small}
  \begin{tabular}{lrcccrrc}
    \toprule
    Benchmark & Tasks & Init/Inc & $R$ & $s$ & $L_0$ & $\lambda$ & First/Later Epochs \\
    \midrule
    CIFAR-100 & 10 & 10/10 & 16 & 32 & 512 & 40 & 5/5 \\
    CIFAR-100 & 20 & 5/5 & 16 & 32 & 256 & 90 & 5/5 \\
    CIFAR-100 & 50 & 2/2 & 16 & 32 & 512 & 70 & 5/5 \\
    CUB-200 & 10 & 20/20 & 16 & 32 & 256 & 80 & 10/10 \\
    ImageNet-R & 10 & 20/20 & 32 & 32 & 128 & 40 & 5/5 \\
    ImageNet-R & 20 & 10/10 & 64 & 32 & 128 & 60 & 5/5 \\
    ImageNet-R & 50 & 4/4 & 64 & 32 & 128 & 60 & 5/5 \\
    Cars-196 & 10 & 20/20* & 32 & 32 & 96 & 120 & 50/50 \\
    Office-Home & 4 & 65/65 & 64 & 32 & 128 & 60 & 15/15 \\
    DomainNet & 6 & 345/345 & 64 & 32 & 128 & 60 & 15/15 \\
    \bottomrule
  \end{tabular}
  \end{small}
  \end{center}
  \begin{footnotesize}*Cars-196 contains 196 classes: 9 tasks of 20 classes and a final task of 16 classes.\end{footnotesize}
\end{table}

\subsection{Resource Accounting and Solver Efficiency}
\label{app:resources}

\begin{table}[ht]
  \caption{Fine-grained memory and persistent storage comparison on CIFAR-100 across 10, 20 and 50 tasks under seed 1993.}
  \label{tab:app_storage}
  \vskip 0.08in
  \begin{center}
  \begin{small}
  \renewcommand{\arraystretch}{1.1}
  \resizebox{\textwidth}{!}{%
  \setlength{\tabcolsep}{5.5pt}
  \begin{tabular}{clrrrrcr}
    \toprule
    Dataset & Method & Core Adapter (M) & Method Aux (MiB) & Shared CA (MiB) & Total CL Storage (MiB) & Mergeable & NVML Peak (GiB) \\
    \midrule
    \multirow{5}{*}{\rotatebox[origin=c]{90}{\footnotesize CIFAR100-10}}
      & BiLoRA & 0.720 & 0.38 & 0.00 & 3.42 & Yes & 13.641 \\
      & MOS & 3.043 & 12.77 & 225.29 & 250.26 & No & 5.426 \\
      & TUNA & 3.348 & 0.00 & 225.29 & 238.36 & No & 2.410 \\
      & E2-LoRA & 226.492 & 2.46 & 225.59 & 1{,}615.41 & Yes & 11.930 \\
      & RSR-LoRA & 1.327 & 4.50 & 225.59 & 235.44 & Yes & 8.086 \\
    \midrule
    \multirow{5}{*}{\rotatebox[origin=c]{90}{\footnotesize CIFAR100-20}}
      & BiLoRA & 1.440 & 0.75 & 0.00 & 6.54 & Yes & 13.934 \\
      & MOS & 6.086 & 24.38 & 225.29 & 273.48 & No & 5.449 \\
      & TUNA & 6.391 & 0.00 & 225.29 & 249.96 & No & 2.422 \\
      & E2-LoRA & 226.492 & 4.92 & 225.59 & 1{,}684.42 & Yes & 12.098 \\
      & RSR-LoRA & 1.327 & 4.50 & 225.59 & 235.44 & Yes & 8.086 \\
    \midrule
    \multirow{5}{*}{\rotatebox[origin=c]{90}{\footnotesize CIFAR100-50}}
      & BiLoRA & 3.600 & 1.88 & 0.00 & 15.90 & Yes & 13.941 \\
      & MOS & 15.216 & 59.21 & 225.29 & 343.13 & No & 5.473 \\
      & TUNA & 15.520 & 0.00 & 225.29 & 284.79 & No & 2.455 \\
      & E2-LoRA & 226.492 & 12.30 & 225.59 & 1{,}748.36 & Yes & 22.461 \\
      & RSR-LoRA & 1.327 & 4.50 & 225.59 & 235.44 & Yes & 8.086 \\
    \bottomrule
  \end{tabular}}
  \end{small}
  \end{center}
\end{table}

\textbf{Unified accounting definitions.} The core adapter coefficient capacity across the $24$ wrapped ViT-B/16 layers is $P_{\mathrm{adapter}} = 12 R [768 + 2304 + 768 + 3072] = 82{,}944 R$, corresponding to $1.327104\text{ M}$ at $R = 16$, $2.654208\text{ M}$ at $R = 32$, and $5.308416\text{ M}$ at $R = 64$, where $1\text{ M} = 10^6$ coefficients and $1\text{ MiB} = 2^{20}\text{ B}$. Persistent RCSM sketches occupy $4.50\text{ MiB}$, comprising $24 \times 768 \times 32 \times 8\text{ B}$ in FP64 factors, whereas Gaussian CA covariances scale as $O(C_{\mathrm{seen}} d^2)$, requiring $225.59\text{ MiB}$ for $100$ classes and $451.17\text{ MiB}$ for $200$ classes. \emph{Total persistent CL storage} is measured as the aggregate memory footprint of all unique tensors retained during continual training, including adapter parameters, classifier heads, active rank information, covariance sketches and classifier alignment statistics. \emph{Peak GPU memory} is measured via external NVML process polling, which differs from CUDA allocator peaks that reset before scans. Adapter coefficient capacity counts the allocated entries of the low-rank factors, independently of whether they are updated through gradient-based optimization or direct spectral replacement. For methods with dynamic rank allocation, the allocated capacity and the active rank may differ across tasks. Auxiliary state and classifier-alignment statistics are accounted for separately. The fixed-capacity property of RSR-LoRA applies to its core adapter and fixed-width covariance sketches. Its total persistent storage additionally includes classifier parameters and class-dependent statistics.

\textbf{Archived end-to-end solver efficiency.} Table~\ref{tab:app_efficiency} compares archived implementations of the spectral solver on 10-task CIFAR-100 with $L_0=512$, $\lambda=60$, $R=16$. Factorization and reduced-precision computation decrease the observed training time relative to the native FP64 implementation, with speedups of up to $1.43\times$. These measurements characterize implementation-level improvements within RSR-LoRA.

\begin{table}[ht]
  \caption{Archived CIFAR-100 10-task end-to-end solver timing comparison.}
  \label{tab:app_efficiency}
  \vskip 0.08in
  \begin{center}
  \begin{small}
  \begin{tabular}{lccccc}
    \toprule
    Solver Variant & Final (\%) & AA (\%) & $F$ (pp) & Runtime (s) & Speedup vs.\ Native FP64 \\
    \midrule
    Native FP64 & 92.05 & 94.797 & 2.6000 & 11{,}810.42 & $1.00\times$ \\
    FP64 Factorized & 91.87 & 94.692 & 2.6444 & 9{,}572.12 & $1.23\times$ \\
    FP64 Factorized + Zero Rows & 91.97 & 94.754 & 2.5667 & 9{,}307.83 & $1.27\times$ \\
    FP32 Full & 91.92 & 94.720 & 2.6333 & 8{,}237.78 & $1.43\times$ \\
    \bottomrule
  \end{tabular}
  \end{small}
  \end{center}
\end{table}

\section{Additional Experiments}
\label{app:ablations}

\subsection{Real ViT Output-Direction Reuse and Historical Functional Drift}
\label{app:ablation_b2}

To complement Figures~\ref{fig:motivation}c--e without repeating their output-subspace energy decomposition or counterfactual loss analysis, we report layerwise output-direction reuse, counterfactual boundary truncation ratios, and relative historical functional drift, abbreviated as HFD, on real ViT-B/16-IN21K checkpoints trained on 10-task and 50-task ImageNet-R. Measurements are collected on a fixed 200-image post-hoc diagnostic set. At each task boundary $t$, relative HFD on previously seen inputs $X$ is evaluated directly as $\frac{\|D X^\top\|_F^2}{\|[W_0 + M_{t-1}]X^\top\|_F^2 + 10^{-24}}$.

\begin{table}[ht]
  \caption{Real ViT-B/16 output-direction reuse, counterfactual boundary truncation ratio and relative Historical Functional Drift (HFD) across all layer$\times$task transitions on 10-task and 50-task ImageNet-R.}
  \label{tab:app_b2_reuse_hfd}
  \begin{center}
  \begin{small}
  \begin{tabular}{llcccccc}
    \toprule
    Setting & Module & Rows & Reuse Med. & Reuse Range & Trunc. Ratio & HFD Med. & First $\to$ Last HFD \\
    \midrule
    10-Task & QKV & 108 & 0.272 & 0.184--0.639 & 0.399 & $6.63\text{e-}6$ & $8.62\text{e-}6 \to 6.02\text{e-}6$ \\
    10-Task & FC1 & 108 & 0.297 & 0.237--0.691 & 0.379 & $3.31\text{e-}6$ & $4.16\text{e-}6 \to 3.06\text{e-}6$ \\
    50-Task & QKV & 588 & 0.328 & 0.227--0.544 & 0.293 & $4.01\text{e-}7$ & $4.68\text{e-}7 \to 2.79\text{e-}7$ \\
    50-Task & FC1 & 588 & 0.304 & 0.185--0.728 & 0.330 & $2.00\text{e-}7$ & $3.32\text{e-}7 \to 1.46\text{e-}7$ \\
    \bottomrule
  \end{tabular}
  \end{small}
  \end{center}
\end{table}

\begin{table*}[ht]
  \caption{Controlled 10-task ImageNet-R diagnostic comparison under shared frozen features. Median values are reported as FC1/QKV. Net Reuse and Learned Reuse project $M_t - M_{t-1}$ and $M_t - M_{\text{anchor}}$ onto $\operatorname{col}(M_{t-1})$. AFD is $\|DX^\top\|_F^2$ and Adapter HFD normalizes AFD by $\|M_{t-1}X^\top\|_F^2$.}
  \label{tab:app_b2_controlled}
  \centering
  \small
  \setlength{\tabcolsep}{5pt}
  \begin{tabular}{lcccccc}
    \toprule
    Method & Net Reuse & Learned Reuse & AFD & Adapter HFD & Last-Acc (\%) & Fgt (pp) \\
    \midrule
    Shared-SGD & 0.437/0.544 & 0.437/0.544 & 307.26/11.02 & 0.0248/0.0166 & 75.87 & 3.43 \\
    Frozen-Output + Risk & 0.370/0.296 & 0.063/0.070 & 138.06/205.40 & 0.00741/0.0227 & 77.87 & 5.90 \\
    Full RSR-LoRA & 0.285/0.269 & 0.285/0.269 & 122.46/172.53 & 0.00679/0.0182 & 78.57 & 5.26 \\
    \bottomrule
  \end{tabular}
\end{table*}

Table~\ref{tab:app_b2_reuse_hfd} shows that learned ViT updates exhibit substantial historical output-direction reuse, with median reuse ratios ranging from 0.272 to 0.328 across the examined settings. Relative HFD remains on the order of $10^{-7}$--$10^{-6}$, with lower median values at the final task boundary than at the first. Counterfactual truncation retaining $\lfloor 0.5R \rfloor$ directions yields median discarded-norm ratios of 29.3\%--39.9\%. Table~\ref{tab:app_b2_controlled} separates net reuse($M_t - M_{t-1}$ from post-truncation learned reuse $M_t - M_{\text{anchor}}$. For Frozen-Output + Risk, high Net Reuse stems largely from boundary truncation. Learned Reuse falls to $0.063/0.070$, lying solely in discarded directions. Shared-SGD shows the highest Learned Reuse because factorized updates keep $B(\Delta A)\in\operatorname{col}(B)$ without drift control. As reuse is scale-invariant, this yields large FC1 drift alongside conservative QKV updates and under-adaptation. By avoiding truncation and pairing spectral replacement with RCSM, RSR-LoRA sustains $0.285/0.269$ genuine reuse while improving AFD, Adapter HFD, Last-Acc and forgetting over Frozen-Output + Risk.

\subsection{Fixed-State Spectral Optimality and Risk Monotonicity}
\label{app:ablation_b3}

We audit the structured spectral solver from Section~\ref{sec:small_core} and the risk certificate established in Theorem~\ref{thm:risk} and Proposition~\ref{prop:budget} across $72$ real fixed ViT states, comprising $36$ from CIFAR-100 and $36$ from ImageNet-R spanning $3$ task positions, $2$ batches, $3$ transformer blocks and both QKV and FC1 layers. All solvers optimize the identical surrogate objective $\Phi_\lambda(Z)$ and the relative objective gap is measured as $|\Delta\Phi| = \frac{|\Phi_\lambda(Z) - \Phi_\lambda(Z_{\text{Dense-FP64}})|}{\max\{|\Phi_\lambda(Z_{\text{Dense-FP64}})|, 10^{-12}\}}$.

\begin{table}[ht!]
  \caption{Fixed-state surrogate optimality across 72 real ViT states. CPU timings measure single-state solver execution only.}
  \label{tab:app_b3_solver}

  \begin{center}
  \begin{small}
  \begin{tabular}{llcccc}
    \toprule
    Dataset & Solver (Iters) & Med.\ $|\Delta\Phi|$ ($\downarrow$) & Max $|\Delta\Phi|$ ($\downarrow$) & CPU Med.\ (s) & Fallbacks \\
    \midrule
    \multirow{4}{*}{CIFAR-100}
      & Dense-FP64 (0) & 0 & 0 & 1.552 & 0 \\
      & Structured-FP64 (0) & $2.12\text{e-}16$ & $1.05\text{e-}15$ & 0.331 & 0 \\
      & Factor-SGD (100) & 0.988 & 1.000 & 35.636 & -- \\
      & Factor-AdamW (100) & 0.0488 & 0.899 & 38.478 & -- \\
    \midrule
    \multirow{4}{*}{ImageNet-R}
      & Dense-FP64 (0) & 0 & 0 & 1.582 & 0 \\
      & Structured-FP64 (0) & $3.04\text{e-}16$ & $1.18\text{e-}15$ & 0.413 & 0 \\
      & Factor-SGD (100) & 0.994 & 1.000 & 36.759 & -- \\
      & Factor-AdamW (100) & 0.0274 & 3.140 & 39.313 & -- \\
    \bottomrule
  \end{tabular}
  \end{small}
  \end{center}
\end{table}

Across the 72 examined ViT states, Structured-FP64 matches Dense-FP64 to numerical precision, with a maximum relative objective gap of $1.18\times10^{-15}$ and zero fallbacks. The structured implementation achieves $3.8\times$--$4.7\times$ lower median CPU solver times, with independent timing runs showing consistent improvements. Note that Table\ref{tab:app_b3_solver} audits exact optimization of the fixed single-step non-convex surrogate $\Phi_\lambda(Z)$. Under this fixed-state surrogate benchmark, running 100 inner iterations of Factor-SGD or Factor-AdamW still leaves nonzero optimality gaps at substantially higher CPU cost, confirming the advantage of the closed-form structured solver for accurately solving Eq~\ref{eq:penalized_surrogate}. Central-difference checks yield a maximum absolute gradient discrepancy of $1.91\times10^{-12}$ across 144 evaluations. Finally, the fixed-state $\lambda$ sweep records zero violations in 324 monotonicity comparisons and 324 drift-bound checks per dataset. These results provide numerical evidence consistent with the structured solver equivalence and the fixed-state drift guarantees of Proposition~\ref{prop:budget}.

\subsection{Additional Hyperparameter Sensitivity Studies}
\label{app:ablation_sensitivity}

\begin{figure}[ht]
  \centering
  \includegraphics[width=0.95\textwidth]{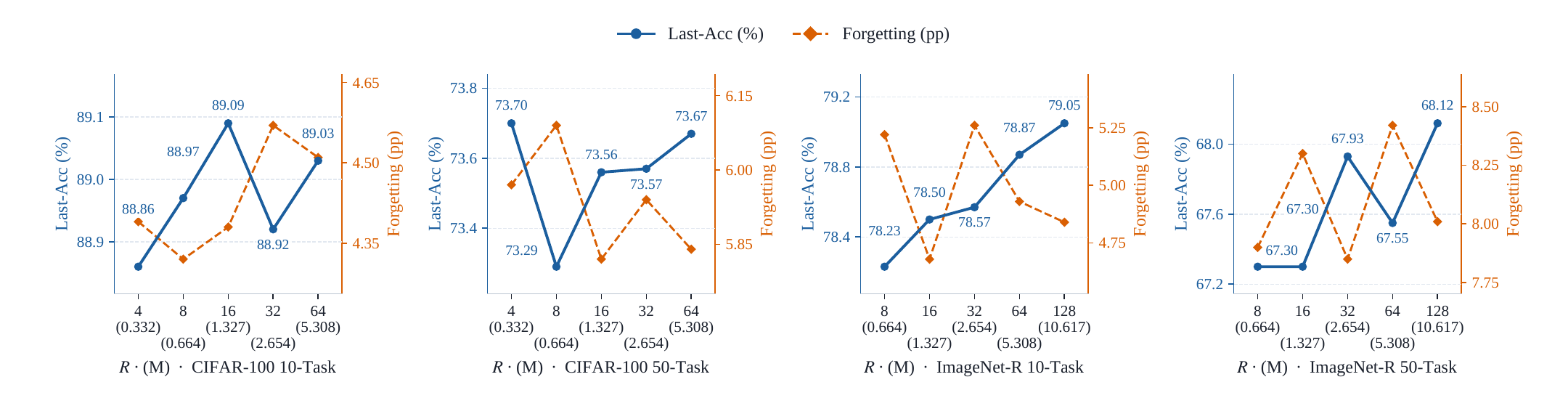}
  \vskip -0.04in
  \caption{Sensitivity to adapter rank $R$ across 10-task and 50-task CIFAR-100 and ImageNet-R benchmarks.}
  \label{fig:app_sens_rank}
\end{figure}

\begin{figure}[ht]
  \centering
  \includegraphics[width=0.95\textwidth]{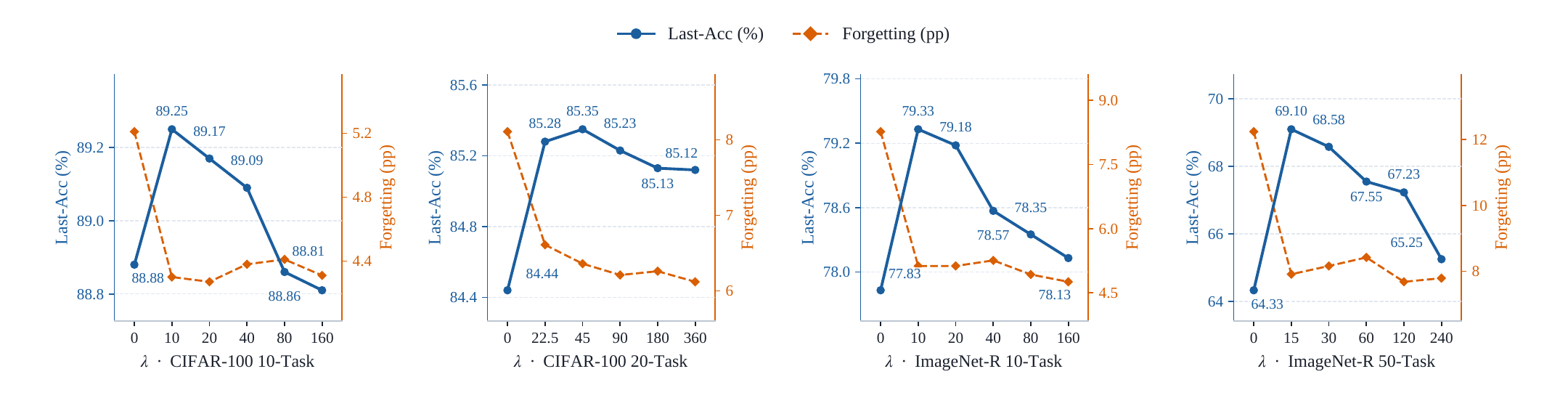}
  \vskip -0.04in
  \caption{Sensitivity to the functional-drift risk weight $\lambda$ across 10--50 task CIFAR-100 and ImageNet-R benchmarks (unified linear head, no classifier alignment).}
  \label{fig:app_sens_lambda}
\end{figure}

\begin{figure}[ht]
  \centering
  \includegraphics[width=0.95\textwidth]{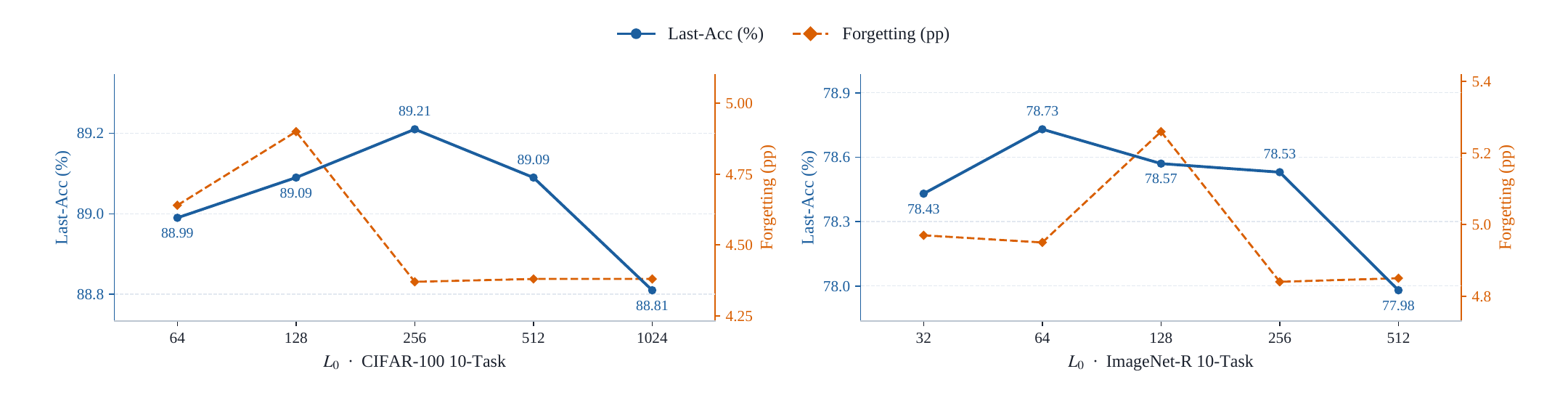}
  \vskip -0.04in
  \caption{Sensitivity to per-batch initial curvature $L_0$ on 10-task CIFAR-100 and ImageNet-R.}
  \label{fig:app_sens_L0}
\end{figure}

Figures~\ref{fig:app_sens_rank}--\ref{fig:app_sens_L0} complete the hyperparameter sensitivity analysis alongside Figure~\ref{fig:sensitivity_sketch} in Section~\ref{sec:exp_ablation}.

\textbf{Adapter Rank $R$.} Figure~\ref{fig:app_sens_rank} illustrates the overall effect of the rank budget $R$ across datasets and task horizons. On low-shift benchmarks such as CIFAR-100, performance saturates quickly at small ranks, confirming that joint spectral recycling effectively utilizes a compact fixed subspace without requiring large capacity. Under stronger domain shift on ImageNet-R, larger ranks generally yield higher final accuracy, although the improvements are non-monotonic in the 50-task setting. Increasing $R$ also increases adapter storage linearly, highlighting the trade-off between representational capacity and parameter efficiency. Overall, the method remains stable across a broad range of ranks, with compact ranks sufficing for low-shift benchmarks and moderately larger ranks benefiting high-shift sequences.

\textbf{Protection Weight $\lambda$.} Figure~\ref{fig:app_sens_lambda} illustrates the interaction between historical protection and new-task adaptation. Introducing a positive risk weight reduces forgetting relative to $\lambda=0$ across the examined settings. Excessively large values can reduce final accuracy, preserving prior knowledge at the expense of reduced plasticity and slower adaptation to new tasks.

\textbf{Initial Curvature $L_0$.} Figure~\ref{fig:app_sens_L0} demonstrates the robustness of the proposed update to the choice of initial curvature $L_0$. Because the backtracking line search adaptively doubles the curvature whenever the majorizer condition is violated, an underestimated $L_0$ still yields valid and stable updates, primarily incurring modest additional backtracking overhead rather than degrading accuracy. Conversely, an overly conservative $L_0$ leads to smaller step sizes and slightly more cautious adaptation within each minibatch. Within a broad moderate range, both final accuracy and forgetting remain consistent, confirming that reliable optimization does not rely on fragile step-size tuning.

\subsection{Effect of Classifier Alignment}
\label{app:ca_ablation}

\paragraph{Experimental setup.} To examine whether the performance gains of RSR-LoRA depend on the choice of classifier alignment (CA), we compare two alignment strategies across four 10-task class-incremental learning benchmarks. Specifically, we evaluate RSR-LoRA with standard Gaussian prototype-based classifier alignment (\textit{Standard CA}) and the shift-compensated classifier alignment adopted in our main experiments (\textit{Shift-Compensated CA}), as described in Appendix~\ref{app:head_ca}. Both variants share the same spectral replacement mechanism,
historical covariance majorant, rank budget, and training configuration, differing only in their post-task classifier alignment strategy. We additionally include E$^2$-LoRA as a reference to assess the effectiveness of RSR-LoRA under standard classifier alignment.

\begin{table*}[t]
\centering
\caption{Effect of classifier alignment on four 10-task class-incremental learning benchmarks with ViT-B/16-IN21K.}
\label{tab:ca_ablation}
\setlength{\tabcolsep}{3.5pt}
\renewcommand{\arraystretch}{1.15}
\resizebox{\textwidth}{!}{
\begin{tabular}{lcccccccccccc}
\toprule
\multirow{2}{*}{Method}
& \multicolumn{3}{c}{Cars-196}
& \multicolumn{3}{c}{ImageNet-R}
& \multicolumn{3}{c}{CIFAR-100}
& \multicolumn{3}{c}{CUB-200} \\
\cmidrule(lr){2-4}
\cmidrule(lr){5-7}
\cmidrule(lr){8-10}
\cmidrule(lr){11-13}
& Last-Acc $\uparrow$ & Fgt $\downarrow$ & Inc-Acc $\uparrow$
& Last-Acc $\uparrow$ & Fgt $\downarrow$ & Inc-Acc $\uparrow$
& Last-Acc $\uparrow$ & Fgt $\downarrow$ & Inc-Acc $\uparrow$
& Last-Acc $\uparrow$ & Fgt $\downarrow$ & Inc-Acc $\uparrow$ \\
\midrule
E$^2$-LoRA
& 76.18 & 8.77 & 81.80
& 81.85 & 4.23 & 86.29
& 91.92 & 3.33 & 94.96
& 88.71 & 6.06 & 92.89 \\
\midrule
RSR-LoRA (Standard CA)
& 76.68 & \textbf{7.26} & 82.49
& 82.45 & \textbf{4.18} & 86.45
& 92.06 & \textbf{2.73} & 94.80
& 89.44 & 4.73 & 93.02 \\
RSR-LoRA (Shift-Compensated CA)
& \textbf{77.85} & 11.28 & \textbf{84.65}
& \textbf{82.73} & \textbf{4.18} & \textbf{86.82}
& \textbf{92.08} & 3.00 & \textbf{95.05}
& \textbf{90.02} & \textbf{4.01} & \textbf{93.20} \\
\bottomrule
\end{tabular}
}
\end{table*}

\paragraph{Results and analysis.} Table~\ref{tab:ca_ablation} shows that RSR-LoRA with standard CA already achieves higher Last-Acc and lower forgetting than E$^2$-LoRA across all four benchmarks, while also improving Inc-Acc on three of them. In particular, under standard CA, RSR-LoRA improves Last-Acc by 0.50, 0.60, 0.14, and 0.73 percentage points on Cars-196, ImageNet-R, CIFAR-100, and CUB-200, respectively. These results indicate that the performance advantages of RSR-LoRA persist under conventional classifier alignment, supporting the effectiveness of the proposed spectral recycling mechanism. Adopting shift-compensated CA further improves both Last-Acc and Inc-Acc across all four benchmarks, with average gains of 0.51 and 0.74 percentage points, respectively. The largest improvements are observed on Cars-196, where Last-Acc and Inc-Acc increase by 1.17 and 2.16 percentage points. The effect on forgetting, however, varies across datasets. While forgetting decreases on CUB-200 and remains unchanged on ImageNet-R, it increases on CIFAR-100 and Cars-196. This observation suggests that improved overall classification performance can coexist with increased forgetting, reflecting the interaction between classifier recalibration and continual adaptation. Overall, these results demonstrate the compatibility of RSR-LoRA with different classifier alignment strategies and show that its empirical advantages persist under standard CA.

\subsection{Rank Capacity and Output Reuse in Synthetic Streams}
\label{app:ablation_b1_ext}

\paragraph{Protocol.} We evaluate $64\times64$ linear maps with rank-8 teacher subspaces, 2,048 training and 2,048 test samples per task, 30 update steps per task, and seed 1993. We vary the adapter budget $R\in\{8,16,32\}$ with sketch width $s=8$. RSR-LoRA and Frozen-Output use $\lambda=10$, Spectral-Only uses $\lambda=0$, and Shared-SGD uses a learning rate of 0.3. Frozen-Output reserves $\lfloor R/2\rfloor$ directions from its budget but freezes only retained directions whose singular values exceed $10^{-10}$ times the largest singular value. The input/output overlap pairs are $(0,1)$ in S1, $(0,0)$ in S2, and $(0.5,1)$ in S3 and S4. S3 uses compatible targets. S4 reverses the signs of the first four teacher coefficients on odd task indices. We also evaluate all 25 pairs in $\{0,0.25,0.5,0.75,1\}^2$. The three protocols are two noiseless tasks, four noiseless tasks, and four tasks with noise standard deviation $0.01$. Together these yield $3\times3\times4\times(4+25)=1{,}044$ sequences, including the cases in Table~\ref{tab:ablation_synthetic}.

\paragraph{Measurements.} New MSE is the final model's test MSE on the last task. Drift is the mean squared change in outputs from the penultimate to the final model over all prior test inputs. It measures one transition and can be small even when earlier tasks were poorly fitted. Effective rank $r$ uses an absolute singular-value threshold of $10^{-10}$. Utilization is $r/R$.


\begin{table}[ht]
  \caption{Final-boundary results by scenario and rank. Each pair reports new-task MSE and drift. The last column gives effective ranks in the same order as the three protocols. At fixed $R$, divide each rank by $R$ to obtain utilization.}
  \label{tab:app_b1_4task}
  \begin{center}
  \begin{small}
  \begin{tabular}{@{}llrrrrrrrc@{}}
    \toprule
    & & & \multicolumn{2}{c}{2 tasks, $\sigma=0$}
    & \multicolumn{2}{c}{4 tasks, $\sigma=0$}
    & \multicolumn{2}{c}{4 tasks, $\sigma=0.01$} & \\
    \cmidrule(lr){4-5}\cmidrule(lr){6-7}\cmidrule(lr){8-9}
    Case & Method & $R$ & MSE & Drift & MSE & Drift & MSE & Drift & $r$ \\
    \midrule
    S1 & Shared-SGD & 8 & 8.35e-5 & 5.37e-3 & 2.16e-6 & 1.79e-3 & 1.04e-4 & 1.79e-3 & 8/8/8 \\
     &  & 16 & 3.94e-7 & 4.43e-3 & 2.54e-7 & 1.96e-3 & 1.02e-4 & 1.96e-3 & 8/8/16 \\
     &  & 32 & 5.23e-8 & 3.12e-3 & 6.97e-9 & 2.72e-3 & 1.01e-4 & 2.72e-3 & 8/8/32 \\
     & Spectral-Only & 8 & 7.13e-32 & 2.81e-30 & 1.41e-30 & 8.50e-28 & 1.01e-4 & 7.15e-7 & 8/8/8 \\
     &  & 16 & 7.59e-32 & 1.39e-30 & 1.45e-30 & 8.59e-28 & 1.01e-4 & 1.83e-7 & 8/8/16 \\
     &  & 32 & 4.62e-32 & 2.47e-30 & 1.39e-30 & 8.51e-28 & 1.01e-4 & 6.52e-29 & 8/8/32 \\
     & Frozen-Output & 8 & 4.55e-2 & 1.14e-2 & 4.52e-2 & 3.75e-3 & 4.53e-2 & 3.75e-3 & 8/8/8 \\
     &  & 16 & 5.68e-2 & 1.47e-31 & 5.68e-2 & 2.83e-31 & 5.70e-2 & 2.38e-7 & 8/8/16 \\
     &  & 32 & 5.68e-2 & 1.82e-31 & 5.68e-2 & 4.47e-31 & 5.70e-2 & 1.23e-7 & 8/8/24 \\
     & RSR-LoRA & 8 & 2.59e-31 & 1.49e-28 & 1.14e-7 & 3.72e-28 & 1.01e-4 & 2.87e-7 & 8/8/8 \\
     &  & 16 & 2.81e-31 & 1.62e-28 & 1.14e-7 & 3.81e-28 & 1.01e-4 & 1.60e-7 & 8/8/16 \\
     &  & 32 & 3.40e-31 & 1.73e-28 & 1.14e-7 & 3.68e-28 & 1.01e-4 & 2.57e-28 & 8/8/32 \\
    \midrule
    S2 & Shared-SGD & 8 & 4.51e-3 & 8.00e-2 & 1.14e-2 & 6.36e-2 & 1.15e-2 & 6.36e-2 & 8/8/8 \\
     &  & 16 & 8.57e-4 & 2.71e-2 & 2.60e-3 & 3.56e-2 & 2.70e-3 & 3.56e-2 & 16/16/16 \\
     &  & 32 & 1.49e-6 & 9.34e-3 & 1.03e-4 & 1.55e-2 & 2.05e-4 & 1.55e-2 & 16/32/32 \\
     & Spectral-Only & 8 & 1.14e-2 & 1.14e-2 & 1.89e-2 & 1.58e-2 & 5.84e-3 & 4.18e-2 & 8/8/8 \\
     &  & 16 & 1.98e-31 & 1.04e-29 & 1.17e-2 & 6.88e-3 & 1.56e-3 & 1.89e-2 & 16/16/16 \\
     &  & 32 & 1.44e-30 & 6.96e-30 & 4.90e-31 & 5.53e-30 & 1.01e-4 & 1.60e-28 & 16/32/32 \\
     & Frozen-Output & 8 & 1.14e-2 & 1.14e-2 & 1.17e-2 & 1.39e-2 & 1.18e-2 & 1.39e-2 & 8/8/8 \\
     &  & 16 & 2.04e-31 & 1.83e-30 & 1.14e-7 & 1.40e-2 & 1.01e-4 & 1.40e-2 & 16/16/16 \\
     &  & 32 & 1.49e-31 & 1.70e-30 & 1.14e-7 & 5.13e-3 & 1.01e-4 & 5.13e-3 & 16/24/24 \\
     & RSR-LoRA & 8 & 4.09e-2 & 9.87e-4 & 5.68e-2 & 5.29e-15 & 5.57e-2 & 3.00e-4 & 8/8/8 \\
     &  & 16 & 3.50e-31 & 2.17e-28 & 3.88e-2 & 6.90e-4 & 2.19e-2 & 5.07e-3 & 16/16/16 \\
     &  & 32 & 2.68e-31 & 1.80e-28 & 1.14e-7 & 2.27e-28 & 1.01e-4 & 2.25e-28 & 16/32/32 \\
    \midrule
    S3 & Shared-SGD & 8 & 5.83e-6 & 7.60e-3 & 2.62e-8 & 4.67e-3 & 1.01e-4 & 4.67e-3 & 8/8/8 \\
     &  & 16 & 7.22e-9 & 5.81e-3 & 1.07e-8 & 5.05e-3 & 1.01e-4 & 5.05e-3 & 8/8/16 \\
     &  & 32 & 1.59e-9 & 4.66e-3 & 8.97e-10 & 4.77e-3 & 1.01e-4 & 4.77e-3 & 8/8/32 \\
     & Spectral-Only & 8 & 6.47e-32 & 2.41e-3 & 6.29e-32 & 1.01e-4 & 1.01e-4 & 1.01e-4 & 8/8/8 \\
     &  & 16 & 7.90e-32 & 2.41e-3 & 9.11e-32 & 1.01e-4 & 1.01e-4 & 1.01e-4 & 8/8/16 \\
     &  & 32 & 1.24e-31 & 2.41e-3 & 8.23e-32 & 1.01e-4 & 1.01e-4 & 1.01e-4 & 8/8/32 \\
     & Frozen-Output & 8 & 3.90e-3 & 8.50e-3 & 7.02e-3 & 2.53e-3 & 7.12e-3 & 2.53e-3 & 8/8/8 \\
     &  & 16 & 4.87e-3 & 1.45e-31 & 4.88e-3 & 2.33e-31 & 4.98e-3 & 1.73e-7 & 8/8/16 \\
     &  & 32 & 4.87e-3 & 2.07e-31 & 4.88e-3 & 3.59e-31 & 4.98e-3 & 1.08e-7 & 8/8/24 \\
     & RSR-LoRA & 8 & 4.38e-19 & 8.34e-5 & 2.99e-9 & 2.26e-4 & 1.01e-4 & 2.27e-4 & 8/8/8 \\
     &  & 16 & 4.38e-19 & 8.34e-5 & 2.99e-9 & 2.26e-4 & 1.01e-4 & 2.27e-4 & 8/8/16 \\
     &  & 32 & 4.38e-19 & 8.34e-5 & 2.99e-9 & 2.26e-4 & 1.01e-4 & 2.26e-4 & 8/8/32 \\
    \midrule
    S4 & Shared-SGD & 8 & 6.20e-4 & 7.49e-2 & 1.10e-6 & 3.14e-2 & 1.03e-4 & 3.13e-2 & 8/8/8 \\
     &  & 16 & 3.88e-7 & 8.19e-2 & 2.42e-9 & 3.09e-2 & 1.01e-4 & 3.09e-2 & 8/8/16 \\
     &  & 32 & 7.28e-9 & 7.50e-2 & 2.22e-10 & 3.01e-2 & 1.01e-4 & 3.01e-2 & 8/8/32 \\
     & Spectral-Only & 8 & 8.21e-32 & 6.59e-2 & 8.86e-32 & 3.04e-2 & 1.01e-4 & 3.04e-2 & 8/8/8 \\
     &  & 16 & 1.08e-31 & 6.59e-2 & 7.06e-32 & 3.04e-2 & 1.01e-4 & 3.04e-2 & 8/8/16 \\
     &  & 32 & 8.33e-32 & 6.59e-2 & 7.08e-32 & 3.04e-2 & 1.01e-4 & 3.04e-2 & 8/8/32 \\
     & Frozen-Output & 8 & 1.33e-1 & 8.50e-3 & 1.23e-1 & 2.59e-3 & 1.23e-1 & 2.60e-3 & 8/8/8 \\
     &  & 16 & 1.34e-1 & 2.01e-31 & 1.33e-1 & 3.21e-31 & 1.33e-1 & 1.89e-7 & 8/8/16 \\
     &  & 32 & 1.34e-1 & 2.37e-31 & 1.33e-1 & 4.31e-31 & 1.33e-1 & 9.80e-8 & 8/8/24 \\
     & RSR-LoRA & 8 & 1.03e-17 & 2.25e-3 & 1.98e-7 & 1.37e-2 & 1.01e-4 & 1.37e-2 & 8/8/8 \\
     &  & 16 & 1.03e-17 & 2.25e-3 & 1.98e-7 & 1.37e-2 & 1.01e-4 & 1.37e-2 & 8/8/16 \\
     &  & 32 & 1.03e-17 & 2.25e-3 & 1.98e-7 & 1.37e-2 & 1.01e-4 & 1.37e-2 & 8/8/32 \\
    \bottomrule
    \end{tabular}
  \end{small}
  \end{center}
\end{table}

\begin{table}[ht]
  \caption{Arithmetic means across the $5\times5$ overlap grid. MSE, drift, effective rank and utilization include all 25 coordinates. Reuse averages only the $n$ defined ratios. The three panels correspond to the protocols in Table~\ref{tab:app_b1_4task}.}
  \label{tab:app_b1_grid}
  \begin{center}
  \begin{small}
  \begin{tabular}{@{}lrrrrrrr@{}}
    \toprule
    Method & $R$ & New MSE & Drift & Reuse & $n$ & Mean $r$ & Util. \\
    \midrule
    \multicolumn{8}{@{}l}{\textit{2 tasks, $\sigma=0$}} \\
    Shared-SGD & 8 & 4.730e-4 & 5.057e-2 & 0.3836 & 25 & 8.00 & 100\% \\
     & 16 & 9.811e-5 & 3.942e-2 & 0.3766 & 25 & 13.12 & 82\% \\
     & 32 & 1.147e-6 & 2.923e-2 & 0.3743 & 25 & 13.12 & 41\% \\
    Spectral-Only & 8 & 7.535e-4 & 3.520e-2 & 0.3930 & 24 & 8.00 & 100\% \\
     & 16 & 1.613e-31 & 1.980e-2 & 0.3416 & 24 & 13.12 & 82\% \\
     & 32 & 2.137e-31 & 1.980e-2 & 0.3416 & 24 & 13.12 & 41\% \\
    Frozen-Output & 8 & 1.912e-2 & 1.390e-2 & 0.3037 & 25 & 8.00 & 100\% \\
     & 16 & 1.391e-2 & 5.537e-3 & 5.51e-31 & 20 & 13.12 & 82\% \\
     & 32 & 1.391e-2 & 5.537e-3 & 2.09e-30 & 20 & 13.12 & 41\% \\
    RSR-LoRA & 8 & 3.638e-3 & 2.338e-2 & 0.4020 & 24 & 8.00 & 100\% \\
     & 16 & 3.110e-5 & 8.431e-3 & 0.3416 & 24 & 13.12 & 82\% \\
     & 32 & 3.110e-5 & 8.431e-3 & 0.3416 & 24 & 13.12 & 41\% \\
    \midrule
    \multicolumn{8}{@{}l}{\textit{4 tasks, $\sigma=0$}} \\
    Shared-SGD & 8 & 1.250e-3 & 6.103e-2 & 0.4320 & 25 & 8.00 & 100\% \\
     & 16 & 3.287e-4 & 4.610e-2 & 0.4682 & 25 & 13.12 & 82\% \\
     & 32 & 1.181e-5 & 3.375e-2 & 0.5244 & 25 & 23.36 & 73\% \\
    Spectral-Only & 8 & 1.189e-3 & 4.404e-2 & 0.4321 & 24 & 8.00 & 100\% \\
     & 16 & 5.328e-4 & 2.679e-2 & 0.4471 & 24 & 13.12 & 82\% \\
     & 32 & 2.099e-31 & 2.022e-2 & 0.4077 & 24 & 23.36 & 73\% \\
    Frozen-Output & 8 & 2.405e-2 & 1.267e-2 & 0.3073 & 25 & 8.00 & 100\% \\
     & 16 & 2.107e-2 & 1.297e-2 & 0.0975 & 20 & 13.12 & 82\% \\
     & 32 & 2.347e-2 & 9.665e-3 & 0.0381 & 20 & 18.24 & 57\% \\
    RSR-LoRA & 8 & 5.265e-3 & 3.197e-2 & 0.3897 & 24 & 8.00 & 100\% \\
     & 16 & 2.319e-3 & 2.460e-2 & 0.3945 & 24 & 13.12 & 82\% \\
     & 32 & 4.545e-5 & 1.170e-2 & 0.3519 & 24 & 23.36 & 73\% \\
    \midrule
    \multicolumn{8}{@{}l}{\textit{4 tasks, $\sigma=0.01$}} \\
    Shared-SGD & 8 & 1.355e-3 & 6.102e-2 & 0.3943 & 25 & 8.00 & 100\% \\
     & 16 & 4.308e-4 & 4.610e-2 & 0.4307 & 25 & 14.40 & 90\% \\
     & 32 & 1.132e-4 & 3.375e-2 & 0.4873 & 25 & 27.20 & 85\% \\
    Spectral-Only & 8 & 7.769e-4 & 4.497e-2 & 0.4123 & 25 & 8.00 & 100\% \\
     & 16 & 2.297e-4 & 2.729e-2 & 0.4296 & 25 & 14.40 & 90\% \\
     & 32 & 1.012e-4 & 2.022e-2 & 0.3925 & 25 & 27.20 & 85\% \\
    Frozen-Output & 8 & 2.415e-2 & 1.267e-2 & 0.3074 & 25 & 8.00 & 100\% \\
     & 16 & 2.116e-2 & 1.296e-2 & 0.1122 & 25 & 14.40 & 90\% \\
     & 32 & 2.357e-2 & 9.665e-3 & 0.0695 & 25 & 20.80 & 65\% \\
    RSR-LoRA & 8 & 5.345e-3 & 3.196e-2 & 0.3735 & 25 & 8.00 & 100\% \\
     & 16 & 1.735e-3 & 2.472e-2 & 0.3856 & 25 & 14.40 & 90\% \\
     & 32 & 1.466e-4 & 1.170e-2 & 0.3419 & 25 & 27.20 & 85\% \\
    \bottomrule
    \end{tabular}
  \end{small}
  \end{center}
\end{table}

\paragraph{Shared outputs versus insufficient rank.} Table~\ref{tab:app_b1_4task} distinguishes two effects. In noiseless S1, RSR-LoRA uses eight directions at every budget, so utilization falls to $25\%$ at $R=32$. At $R=8$, Frozen-Output can retain only four directions. At $R=16$ and 32, it can retain all eight, and its two-task drift falls below $2\times10^{-31}$ while its new-task MSE remains $5.68\times10^{-2}$. This higher-budget case more closely matches the full-output-space restriction in Theorem~3.2. Spectral-Only also fits S1, so this comparison supports the benefit of allowing reuse without isolating a benefit from the risk penalty. In noiseless S2, the joint rank is 16 for two tasks and 32 for four. For four tasks, RSR-LoRA uses the full budget at each rank. Its MSE falls from $5.68\times10^{-2}$ to $3.88\times10^{-2}$ and then $1.14\times10^{-7}$. Drift initially rises from $5.29\times10^{-15}$ to $6.90\times10^{-4}$ before falling to $2.27\times10^{-28}$. Thus, the smallest budget allows very little change on old inputs while leaving substantial new-task error.

\paragraph{Compatibility and conflict.} In noiseless four-task S3, Spectral-Only has
lower drift than RSR-LoRA ($1.01\times10^{-4}$ versus $2.26\times10^{-4}$), reversing the two-task ordering. In S4, RSR-LoRA reduces four-task drift from $3.04\times10^{-2}$ to $1.37\times10^{-2}$ relative to Spectral-Only at each budget. The residual drift persists even at $R=32$, where RSR-LoRA uses only eight directions. With $\sigma=0.01$, both methods attain MSE near $10^{-4}$ in S3 and S4, and the drift ordering in each case persists.

\paragraph{Overlap grid.} Reuse measures the fraction of update energy in the previous output subspace. For Frozen-Output, the update is measured from the truncated anchor, whereas drift includes truncation. We omit undefined reuse ratios when the old subspace is empty or update energy is at most $10^{-20}$. The valid coordinates can therefore differ across methods. Table~\ref{tab:app_b1_grid} shows that RSR-LoRA's mean MSE and drift stabilize at $R=16$ in the noiseless two-task grid. With four noiseless tasks, increasing $R$ from 8 to 32 reduces mean MSE from $5.265\times10^{-3}$ to $4.545\times10^{-5}$ and mean drift from 0.03197 to 0.01170. Across all nine protocol--budget combinations, RSR-LoRA has lower mean MSE but higher mean drift than Frozen-Output, and lower mean drift but higher mean MSE than Spectral-Only. At $R=32$, adding noise to the four-task grid raises RSR-LoRA's mean effective rank from 23.36 to 27.20 while mean drift stays near 0.0117. Higher rank utilization alone therefore gives limited information about retention.

\end{document}